 \documentclass[sigconf]{acmart}

\AtBeginDocument{%
  \providecommand\BibTeX{{%
    \normalfont B\kern-0.5em{\scshape i\kern-0.25em b}\kern-0.8em\TeX}}}

\copyrightyear{2027}
\acmYear{2027}
\setcopyright{cc}
\setcctype{by-nc-nd}
\acmConference[KDD 2027] {Proceedings of the 33rd ACM SIGKDD Conference on Knowledge Discovery and Data Mining V.1}{August 1--5, 2027}{San Jose, CA, USA.}
\acmBooktitle{Proceedings of the 33rd ACM SIGKDD Conference on Knowledge Discovery and Data Mining V.1 (KDD 2027), August 1--5, 2027, San Jose, CA, USA}
\acmISBN{979-8-4007-3134-1/2027/08}
\acmDOI{10.1145/3862868.3871124}

\usepackage{colortbl}
\usepackage{mathtools}
\usepackage{graphicx}
\usepackage{xcolor}
\usepackage{xspace}
\usepackage{amsmath}
\usepackage{bbm} 
\usepackage[labelformat=simple]{subcaption}
\usepackage{algorithm}
\usepackage{algpseudocode}
\usepackage{mdwlist}
\usepackage{multirow} 
\usepackage{cuted}
\usepackage{afterpage}
\usepackage{stfloats}
\usepackage{hhline}
\usepackage{tabularx}
\usepackage{amsthm}
\usepackage{enumitem}
\usepackage[skip=4pt]{caption}

\usepackage{pifont}
\usepackage{balance}

\usepackage{wrapfig}
\usepackage{makecell}
\usepackage{tcolorbox}

\newcommand{\hide}[1]{}

\definecolor{ForestGreen}{rgb}{0.133, 0.545, 0.133}
\definecolor{torange}{rgb}{0.949, 0.522, 0.}
\definecolor{lightlavender}{RGB}{240, 240, 255}
\definecolor{lightgrey}{rgb}{0.98, 0.98, 0.98}

\usepackage{pifont}
\newcommand{\gcmark}{\textcolor{ForestGreen}{\ding{51}}}

\newcommand{\method}{\textsc{VLE-Quant}\xspace}
\newcommand{\githublink}{\url{https://github.com/snudatalab/VLE-Quant}\xspace}

 \newtheorem{problem}{Problem}
 \newtheorem{theorem}{Theorem}

\newcolumntype{Y}{>{\centering\arraybackslash}X}
\newcommand{\smallsection}[1]{\noindent\smash{\textbf{#1.}}}
\setlist[itemize]{topsep=1pt, itemsep=0pt}

\newcommand{\model}{\phi}
\newcommand{\task}{\mathcal{T}}

\newcommand{\metricOneOnly}{\mathcal{M}_{target}}
\newcommand{\metricMultiOnly}{\mathcal{M}_{avg}}
\newcommand{\metricVLMOnly}{\mathcal{M}_{VLM}}
\newcommand{\metric}[1]{\mathcal{M}(#1)}
\newcommand{\metricOne}[1]{\mathcal{M}_{target}(#1)}
\newcommand{\metricMulti}[1]{\mathcal{M}_{avg}(#1)}
\newcommand{\metricVLM}[1]{\mathcal{M}_{VLM}(#1)}

\newcommand{\lossMethod}{\mathcal{L}_{\method}}
\newcommand{\lossAlign}{\mathcal{L}_{align}}
\newcommand{\lossRepr}{\mathcal{L}_{repr}}
\newcommand{\lossReg}{\mathcal{R}}

\newcommand{\quantModel}{\phi^{\quantonly}}
\newcommand{\textModel}{\theta_{text}}
\newcommand{\quant}[1]{\mathcal{Q}(#1)}
\newcommand{\quantonly}{\mathcal{Q}}
\newcommand{\matrixM}{\mathbf{M}}

\newcommand{\vleEmb}{\mathbf{z}}
\newcommand{\unitEmb}{\mathbf{u}}
\newcommand{\vleQuantEmb}{\tilde{\mathbf{z}}}
\newcommand{\textEmb}{\mathbf{t}}
\newcommand{\selectedIndex}{\mathcal{I}}

\newcommand{\candidateSet}{\mathcal{C}}
\newcommand{\calibDataset}{\mathcal{D}_{cal}}
\newcommand{\testDataset}{\mathcal{D}_{test}}

\newcommand{\oxfordpets}{\texttt{OxfordPets}\xspace}
\newcommand{\eurosat}{\texttt{EuroSAT}\xspace}
\newcommand{\ucf}{\texttt{UCF101}\xspace}
\newcommand{\caltech}{\texttt{Caltech101}\xspace}
\newcommand{\dtd}{\texttt{DTD}\xspace}
\newcommand{\fgvc}{\texttt{FGVCAircraft}\xspace}
\newcommand{\food}{\texttt{Food101}\xspace}
\newcommand{\flowers}{\texttt{Flowers102}\xspace}
\newcommand{\stanfordcars}{\texttt{StanfordCars}\xspace}
\newcommand{\imagenet}{\texttt{ImageNet}\xspace}

\newcommand{\mmbench}{\texttt{MMBench}\xspace}
\newcommand{\textvqa}{\texttt{TextVQA}\xspace}

\newcommand{\scienceqa}{\texttt{ScienceQA}\xspace}

\newcommand{\oxfordpetsShort}{\texttt{Pets}}
\newcommand{\eurosatShort}{\texttt{SAT}}
\newcommand{\ucfShort}{\texttt{UCF}}
\newcommand{\caltechShort}{\texttt{Cal}}

\newcommand{\fgvcShort}{\texttt{FGVC}}
\newcommand{\foodShort}{\texttt{Food}}
\newcommand{\flowersShort}{\texttt{Flow}}
\newcommand{\stanfordcarsShort}{\texttt{Cars}}
\newcommand{\imagenetShort}{\texttt{I-N}}

\newcommand{\mmbenchShort}{\texttt{MMB}}
\newcommand{\textvqaShort}{\texttt{T-VQA}}

\newcommand{\scienceqaShort}{\texttt{SciQA}}
\newcommand{\clip}{CLIP\xspace}
\newcommand{\clipbasethirtytwo}{CLIP-B/32\xspace}
\newcommand{\basethirtytwo}{B/32\xspace}
\newcommand{\clipbasesixteen}{CLIP-B/16\xspace}
\newcommand{\basesixteen}{B/16\xspace}

\newcommand{\largefourteen}{L/14\xspace}
\newcommand{\openclip}{OpenCLIP\xspace}

\newcommand{\openclipbaseShort}{Base}

\newcommand{\opencliplargeShort}{Large\xspace}
\newcommand{\siglip}{SigLIP\xspace}

\newcommand{\siglipbaseShort}{Base\xspace}

\newcommand{\sigliplargeShort}{Large\xspace}

\newcommand{\llavaseven}{LLaVA-1.5 7B\xspace}
\newcommand{\llavathirteen}{LLaVA-1.5 13B\xspace}

\newcommand{\qwentwofive}{Qwen2.5-VL\xspace}
\newcommand{\qwentwofiveShort}{Q-VL\xspace}
\newcommand{\qwentwofivethree}{Qwen2.5-VL 3B\xspace}
\newcommand{\qwentwofivethreeShort}{Q-VL 3B\xspace}

\newcommand{\llavaonefive}{LLaVA-1.5\xspace}
\newcommand{\llavaShort}{L-1.5\xspace}

\newcommand{\llavasevenShort}{L-1.5 7B\xspace}
\newcommand{\llavathirteenShort}{L-1.5 13B\xspace}

\graphicspath{ {images/} }
\begin{document}

\title[\method: Accurate Quantization of Vision–Language Encoders]{\method: Accurate Quantization of Vision–Language Encoders via Diversity-Aware Calibration and Representation Preservation}


\author{Minjun Kim}
\orcid{0009-0007-1119-5615}
\affiliation{
  \institution{Seoul National University}
  \city{Seoul}
  \country{Republic of Korea}}
\email{minjun.kim@snu.ac.kr}

\author{Jeongin Yun}
 \orcid{0009-0004-5600-9351}
\affiliation{
  \institution{Seoul National University}
  \city{Seoul}
  \country{Republic of Korea}}
\email{yji00828@snu.ac.kr}

\author{Jongjin Kim}
 \orcid{0009-0006-9478-5196}
\affiliation{
  \institution{Seoul National University}
  \city{Seoul}
  \country{Republic of Korea}}
\email{j2kim99@snu.ac.kr}

\author{Jaeri Lee}
 \orcid{0009-0003-4329-8409}
\affiliation{
	\institution{Seoul National University}
	\city{Seoul}
	\country{Republic of Korea}}
\email{jlunits2@snu.ac.kr}

\author{U Kang}
\authornote{Corresponding author.}
\orcid{0000-0002-8774-6950}
\affiliation{
  \institution{Seoul National University}
  \city{Seoul}
  \country{Republic of Korea}}
\email{ukang@snu.ac.kr}


\begin{abstract}
    How can we accurately quantize a reusable Vision-Language Encoder (VLE) model?
VLEs are image encoders in CLIP-like dual-encoder frameworks trained on paired image–text data, which commonly adopt ViT architectures.
Unlike task-specific models, a VLE is reusable across diverse downstream tasks and Vision-Language Models (VLMs), which makes quantization particularly valuable for efficient deployment and end-to-end VLM compression.
However, VLE quantization remains under-explored as most prior work considers VLEs only within VLM compression, either directly applying LLM-oriented heuristics or retaining VLEs at full precision.

In this paper, we conduct a systematic study of VLE quantization, covering problem definition, evaluation design, calibration dataset selection, and an accurate algorithm.
To capture VLEs’ reusable role, we evaluate three complementary axes: intra-domain fidelity, cross-domain generalization, and multi-modal integration.
We show that VLE quantization is highly sensitive to calibration data and that semantically diverse samples yield stronger performance.
Our analysis further indicates that VLE quantization should build upon ViT quantization methods while addressing three additional challenges concerning calibration dataset coverage, cross-modal compatibility, and representation preservation.
Based on these observations, we propose \method, a two-stage framework that first selects diverse calibration samples and then refines quantization parameters via vision-language alignment and representation distillation.
Extensive experiments show that \method achieves the state-of-the-art performance outperforming existing methods.
\end{abstract}


%




\maketitle

\section{Introduction}
\label{sec:intro}
\begin{figure}[!t]
	\centering
	\includegraphics[width=\linewidth]{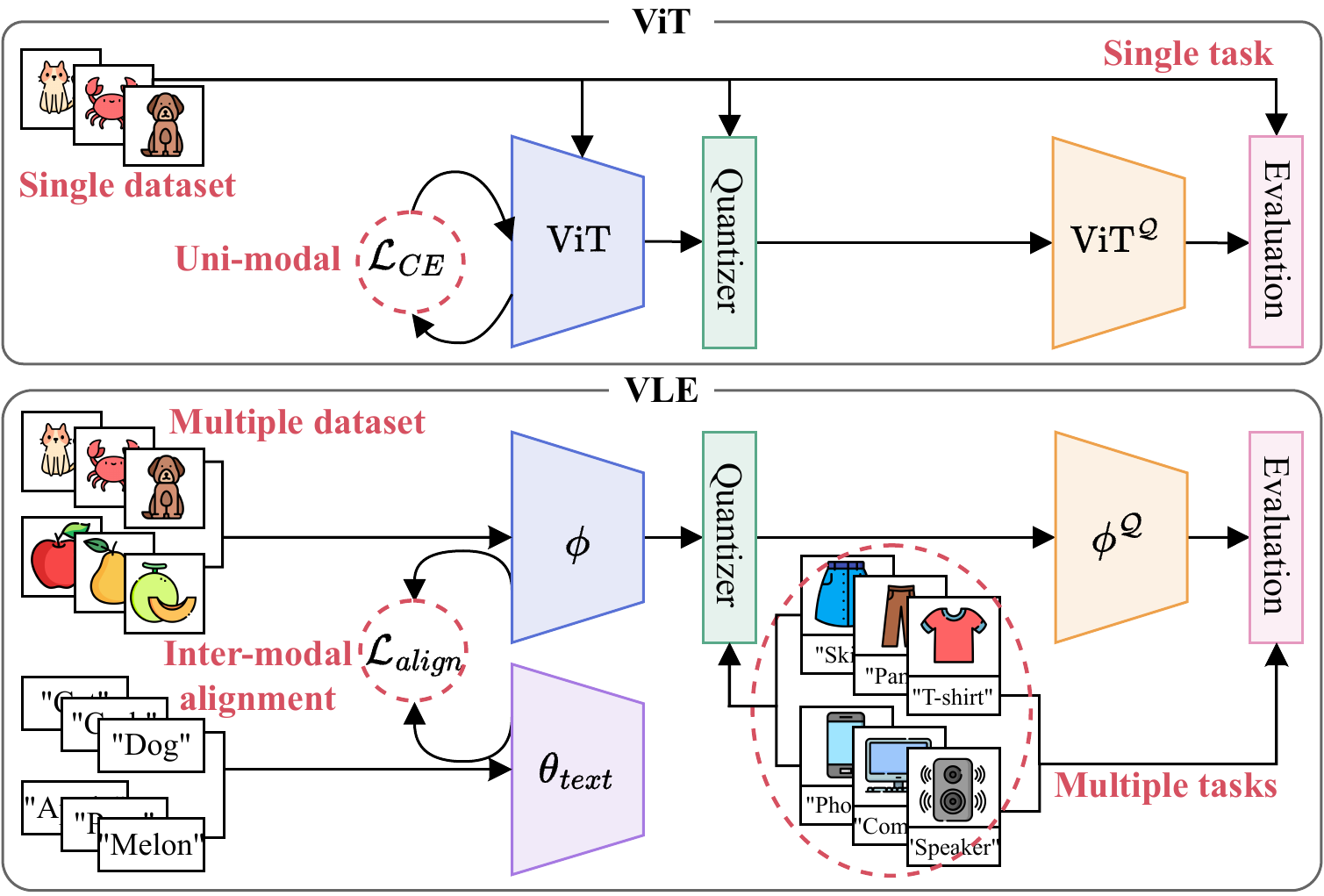}
	\caption{
		Conceptual comparison between task-specific ViT quantization (up) and reusable VLE quantization (down).
		Unlike ViTs on a single target dataset, VLE quantization should preserve cross-modal compatibility and transferable visual representations across multiple downstream tasks and VLMs.
	}
	\label{fig:concept}
\end{figure}

\textit{How can we compress a pre-trained Vision-Language Encoder while maintaining accuracy?}
Despite the success of deep neural networks, deploying them on resource-constrained edge devices remains challenging due to the substantial memory and computational costs.
Model quantization~\cite{SynQ, LampQ, DMLabSurvey, PQQP} mitigates these challenges by converting models into a low-bit format, which achieves higher compression and acceleration with minimal performance loss compared to other compression methods~\cite{Dive, ResCode, ACED, KegNet, Falcon, PET} such as pruning~\cite{PRACTISE, KPrune, SPRINT}, parameter sharing~\cite{RPS, BasisSharing, SharVeT}, and parameter-efficient fine-tuning~\cite{SVFT, DoRA, Pea-KD}.
Prior studies on quantization explore a wide spectrum of models, ranging from CNNs~\cite{AdaRound, N2UQ}, ViTs~\cite{RepQ-ViT, AdaLog}, encoder~\cite{i-BERT, BiBERT}, and decoder-based LLMs~\cite{OPTQ, QuaRot}.


However, quantization of Vision-Language Encoders (VLEs) remains largely under-explored.
VLEs~\cite{CLIP, SigLIP, DFN} are image encoders in CLIP-like dual-encoder frameworks trained on paired image-text data, which are typically built upon Vision Transformer (ViT) architectures~\cite{ViT}.
VLEs provide general-purpose visual representations learned from large-scale image-text data, making them broadly applicable across diverse vision tasks.
Furthermore, VLEs are extensively adopted as vision encoders in Vision-Language Models (VLMs), playing a central role in multi-modal understanding.
Nevertheless, prior work has not systematically investigated quantization strategies tailored to VLEs.
Instead, VLEs are often quantized within the broader scope of VLM compression, either by na\"ively adopting LLM-oriented approaches~\cite{Q-VLM}, or are left unquantized in full precision~\cite{QSLAW}.
This leaves a critical gap in understanding how quantization impacts the general-purpose representations of VLEs.

Despite being largely unexplored in prior work, why is quantization of VLEs an important problem?
This can be understood from two perspectives based on their reusable role.
First, deploying VLEs on edge devices is crucial, as their broad task adaptability amplifies the practical impact of efficient compression~\cite{MobileCLIP, MobileViCLIP}.
Second, beyond standalone vision tasks, VLEs form a performance bottleneck in VLMs, making their quantization decisive for preserving multi-modal accuracy~\cite{LLaVA-MoD, Imp}.
In summary, quantization of VLEs is essential for enabling efficient vision and multi-modal inference under resource-constrained environments.

In this paper, we conduct a systematic study of VLE quantization covering problem definition, evaluation protocol, calibration set selection, and a plug-and-play algorithm for accurate quantization.
Figure~\ref{fig:concept} conceptually illustrates VLEs and the goal of quantizing them.
We begin by defining the VLE quantization problem (see Section~\ref{subsec:problem_definition}) and establishing an evaluation protocol covering performance metrics (see Section~\ref{subsec:metrics}).
Beyond task-specific accuracy, we argue that VLE quantization should be assessed along three axes: \textit{intra-domain fidelity}, \textit{cross-domain generalization}, and \textit{multi-modal integration}.
Our empirical study further reveals that calibration data are a critical component of VLE quantization (see Section~\ref{subsec:calib_dataset}).
Even when the quantizer, bit-width, and VLE are fixed, different calibration subsets lead to substantial performance variation across downstream datasets (see Figure~\ref{fig:calib_observation}).
This sensitivity is particularly important for reusable VLEs, because there is no single target dataset from which calibration samples are naturally drawn.

Then, we show that VLE quantization should be built upon established ViT quantization techniques while tackling additional challenges unique to VLEs (see Section~\ref{sec:comparison}).
Specifically, VLEs share the two challenges that ViT quantization methods primarily target (see Figures~\ref{fig:post_layernorm},~\ref{fig:post_layernorm_channel},~\ref{fig:post_softmax}, and~\ref{fig:post_softmax_analysis}), yet introduce three additional challenges related to \textit{calibration dataset coverage}, \textit{cross-modal compatibility}, and \textit{representation preservation} (see Figure~\ref{fig:difference}).
Based on these insights, we propose \textbf{\method}, a two-stage framework for accurate VLE quantization (see Section~\ref{sec:method}).
In the first stage, \method selects calibration samples from a candidate pool that broadly cover the VLE embedding space.
In the second stage, \method refines the quantization parameters of the quantized encoder by jointly preserving inter-modal compatibility and intra-modal representation.
Note that \method is both powerful and versatile, seamlessly fitting into any quantization strategy applicable to VLEs.


Our contributions are summarized as follows:
\begin{itemize}[label=\textbullet, leftmargin=3.8mm, itemsep=0mm, topsep=0mm]
    \item \textbf{Problem formulation and evaluation.}
    We formally define VLE quantization and characterize the desired behavior of quantized VLEs through intra-domain fidelity, cross-domain generalization, and multi-modal integration (see Sections~\ref{subsec:problem_definition} and~\ref{subsec:metrics}).

    \item \textbf{Calibration dataset selection.}
    We identify calibration dataset selection as a critical component of VLE quantization and discover that semantically diverse calibration samples yield stronger cross-domain performance (see Sections~\ref{subsec:calib_dataset} and~\ref{subsec:comparison_difference}).

    \item \textbf{Analysis.}
    We show that VLEs inherit key activation-level challenges from ViTs, while introducing three additional challenges arising from their reusable and cross-modal nature (see Figures~\ref{fig:post_layernorm},~\ref{fig:post_layernorm_channel},~\ref{fig:post_softmax},~\ref{fig:post_softmax_analysis}, and~\ref{fig:difference}).

    \item \textbf{Method.}
    We propose \method, an accurate VLE quantization framework that combines diversity-aware calibration, vision-language alignment, and representation distillation (see Section~\ref{sec:method}).
    Extensive experiments show that \method consistently achieves the state-of-the-art performance across 10 datasets and 7 models (see Tables~\ref{tab:q1:target} and~\ref{tab:q1:average}).

\end{itemize}
To the best of our knowledge, we are the first to systematically analyze VLE quantization, including its formulation, calibration dataset selection, and a practical solution.
%
All of our implementations are available in \githublink.

\section{Preliminaries and Related Works}
\label{sec:prelim}
%
\begin{figure}[t]
	\centering
	\includegraphics[width=\linewidth]{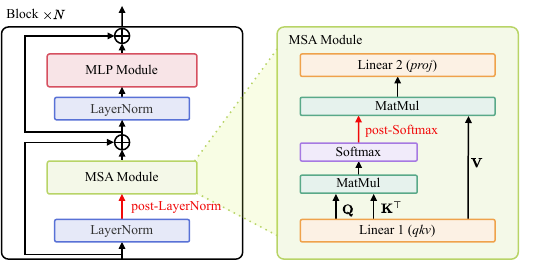}
	\caption{
		Architecture of a ViT model with $N$ blocks.
		The post-LayerNorm and post-SoftMax activations (red) pose the main challenges for ViT quantization.		
	}
	\label{fig:vit_architecture}
\end{figure}
%
%

We briefly describe the preliminaries and related works.
%
We summarize the frequently used notations of our paper in Table~\ref{tab:notation}.

\begin{table}[ht]
	\centering
	\small
	\setlength{\tabcolsep}{4pt}
	\renewcommand{\arraystretch}{1.0}
	\caption{Frequently used notations.}
	\begin{tabular}{
			cl
		}
		\hline
		\toprule
		\textbf{Symbol} & \textbf{Description} \\
		\midrule
		
		$\quant{\cdot; B}$
		& $B$-bit quantization\\
		
		$s, z$
		& Scaling factor and integer offset, respectively \\
		
		$\model$
		& Vision-Language Encoder (VLE) \\
		
		$\quantModel$
		& Quantized VLE model \\
		
		$\textModel$
		& Text encoder model \\
		
		$\vleEmb = \model(\mathbf{x})$
		& Embedding of image $\mathbf{x}$ by VLE $\model$ \\
		
		$\vleQuantEmb = \quantModel(\mathbf{x})$
		& Embedding of image $\mathbf{x}$ by quantized VLE $\quantModel$\\
		
		$\textEmb = \textModel(y)$
		& Embedding of text $y$ by text encoder $\textModel$ \\
		
		\midrule
		
		$\calibDataset, \testDataset$
		& Calibration and test datasets, respectively \\
		
		$(\mathbf{x}_i, y_i)$
		& $i$-th image $\mathbf{x}_i$ and its corresponding text $y_i$ \\
		
		$\candidateSet$
		& Candidate pool of calibration samples \\
		
		$\task, p_{\mathrm{down}}$
		& Downstream tasks and their distribution\\
		
		$S = |\calibDataset|$
		& Size of calibration dataset \\
		
		$\mathbf{K}$
		& Cosine-similarity matrix \\
		
		$\metric{\cdot}$
		& Performance metric \\
		
		$\metricOne{\cdot}$
		& Intra-domain fidelity \\
		
		$\metricMulti{\cdot}$
		& Cross-domain generalization \\
		
		$\metricVLM{\cdot}$
		& Multi-modal integration capability \\
		
		\midrule
		
		$\lossMethod(\cdot)$
		& Final loss function by \method \\
		
		$\lossAlign(\cdot), \lossRepr(\cdot)$
		& Alignment and representation losses, respectively \\
		
		$\lossReg(\cdot)$
		& Regularization term \\
		
		$B$
		& Batch size \\
		
		$\alpha, \beta$
		& Balancing hyperparameters \\
		
		$\tau$
		& Temperature hyperparameter \\
		
		\bottomrule
		\hline
	\end{tabular}
	\label{tab:notation}
\end{table}


\smallsection{ViTs and VLEs}
Vision Transformers (ViTs) are transformer-based vision models primarily trained for supervised image classification on individual datasets~\cite{ViT, DeiT, Swin}.
Extending this paradigm, CLIP-style vision-language pre-training introduces contrastive objectives over large-scale paired image-text data to align visual and textual representations, leading to transferable embeddings and strong zero-shot performance~\cite{CLIP}.
The image encoder in such dual-encoder systems, which we refer to as a \textit{Vision-Language Encoder (VLE)}, functions as a reusable visual backbone and is widely employed in Vision-Language Models (VLMs)~\cite{LLaVA, LLaVA-MoD}.
Despite architectural similarities, the key distinction between ViTs and VLEs lies in their objectives and learned embedding spaces (see Section~\ref{subsec:comparison_difference}).

\smallsection{Network Quantization}
Quantization $\quant{\cdot}$ reduces the numerical precision of weights and activations by mapping high-precision values to a discrete low-bit representation~\cite{GholamiSurvey, SensiMix, ZSQSurvey, Paint}.
We focus on asymmetric uniform quantization~\cite{RTN}, following prior work on ViTs~\cite{LampQ, AdaLog}.
Given a matrix $\matrixM$, its $B$-bit quantized version is defined as
$\quant{\matrixM; B} = \left\lfloor \matrixM/s - z + 0.5 \right\rfloor$,
where $s=(r_{max}-r_{min})/(2^{B}-1)$ denotes the scaling factor,
$z=r_{min}/s + 2^{B-1}$ is the integer offset,
and $(r_{min}, r_{max})$ are the lower and upper bounds of $\matrixM$, respectively.
While some methods quantize only weights~\cite{OPTQ, UniQuanF}, we quantize both weights and activations for efficient low-bit inference~\cite{QuaRot, DuQuant, ZEST}.

\smallsection{Quantization of ViTs}
Existing ViT quantization methods~\cite{PTQ4ViT, VT-PTQ, AdaLog, ERQ} are primarily designed to address two ViT-specific challenges: (1) inter-channel variation in post-LayerNorm activations and (2) power-law distributions in post-SoftMax activations.
Figure~\ref{fig:vit_architecture} provides an overview of the ViT structure and identifies where these challenges occur.
We observe that similar challenges arise in VLEs as well (see Section~\ref{subsec:comparison_similarity}).

\section{Quantization of Vision-Language Encoders}
\label{sec:problem}
We formulate the VLE quantization problem, define the evaluation criteria, and analyze the role of calibration data.

\subsection{Problem Definition}
\label{subsec:problem_definition}
%
Given a pre-trained Vision-Language Encoder (VLE) $\model$, a candidate calibration pool $\candidateSet$, a calibration budget $S$, and a target bit-width $B$, VLE quantization aims to produce a $B$-bit quantized model $\quantModel$ that preserves reusable performance across various tasks $\task$.
We quantify the performance with a metric $\metric{\cdot}$, where higher values indicate better performance (e.g., classification accuracy).
We provide the formal definition as Problem~\ref{problem}.
%
%
\begin{problem}[Quantization of Vision-Language Encoders]
\label{problem}
%
We have a pre-trained VLE $\model$, a candidate calibration pool $\candidateSet=\{(\mathbf{x}_i,y_i)\}_{i=1}^{N}$, a calibration budget $S$, a target bit-width $B$, and a performance metric $\metric{\cdot}$.
The goal is to select a calibration dataset $\calibDataset\subseteq\candidateSet$ of size $S$ and obtain a $B$-bit quantized model $\quantModel$ that maximizes its expected utility over future downstream tasks $\task$:
	\begin{equation}
		\max_{\calibDataset,\quantModel}
		\;
		\mathbb{E}_{\mathcal{T}\sim p_{\mathrm{down}}}
		\left[
		\metric{\quantModel(\model, B; \calibDataset);\mathcal{T}}
		\right],
	\end{equation}
	where the downstream task $\task$ and its distribution
	$p_{\mathrm{down}}$ are unavailable during quantization.
\end{problem}
%
%

\begin{figure}[t]
	\centering
	\includegraphics[width=0.95\linewidth]{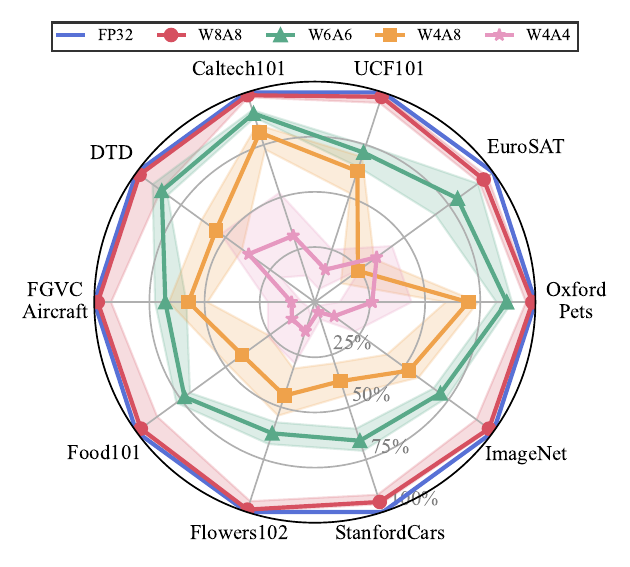}
	\caption{
		Calibration sensitivity of CLIP-B/16~\cite{CLIP} quantized with RepQ-ViT~\cite{RepQ-ViT} across ten downstream tasks.
		Curves denote mean accuracy and shaded regions denote the min-max range over 100 stochastic calibration draws.
		Despite identical settings, calibration choice causes substantial variation.
	}
	\label{fig:calib_observation}
\end{figure}
%

\subsection{Performance Metrics}
\label{subsec:metrics}
How can we measure the performance of compressed VLEs?
Unlike ViT quantization that aims to preserve accuracy on the pre-trained target dataset, VLEs are intended to retain broadly transferable representations across heterogeneous tasks.
Consequently, evaluation should extend beyond target-dataset accuracy and capture general-purpose capability.
We therefore evaluate quantized VLEs along three complementary axes.
These three metrics measure not only fidelity on a single dataset ($\metricOneOnly$), but also generalization across diverse datasets ($\metricMultiOnly$), and furthermore their robustness in multi-modal applications ($\metricVLMOnly$).

\begin{itemize}[label=\textbullet, leftmargin=3.8mm, itemsep=0mm, topsep=1mm]
    \item \textbf{Intra-domain fidelity $\metricOne{\cdot}$.}
	We measure per-dataset accuracy preservation under quantization.
    For every dataset, we compare the accuracy of the quantized model with that of the original full-precision model.

    \item \textbf{Cross-domain generalization $\metricMulti{\cdot}$.}
    We evaluate the transferable capability of VLE after quantization.
    The average accuracy across datasets provides a measure of overall generalization.

    \item \textbf{Multi-modal integration capability $\metricVLM{\cdot}$.}
    We assess whether quantized VLEs remain effective when embedded into multi-modal systems.
    We replace the original encoder with its quantized version and measure the downstream performance, while leaving the other components in full precision.
\end{itemize}

\begin{figure}[t]
	\centering
	\begin{subfigure}[t]{0.48\linewidth}
		\centering
		\includegraphics[width=\linewidth]{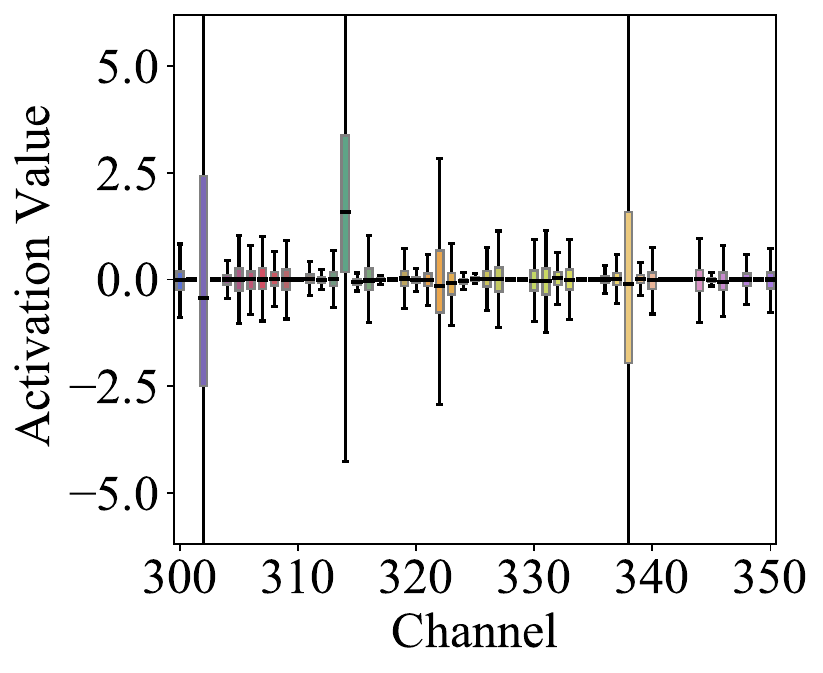}
		\caption{ViT}
		\label{fig:post_layernorm:vit}
	\end{subfigure}
	\hfill
	\begin{subfigure}[t]{0.48\linewidth}
		\centering
		\includegraphics[width=\linewidth]{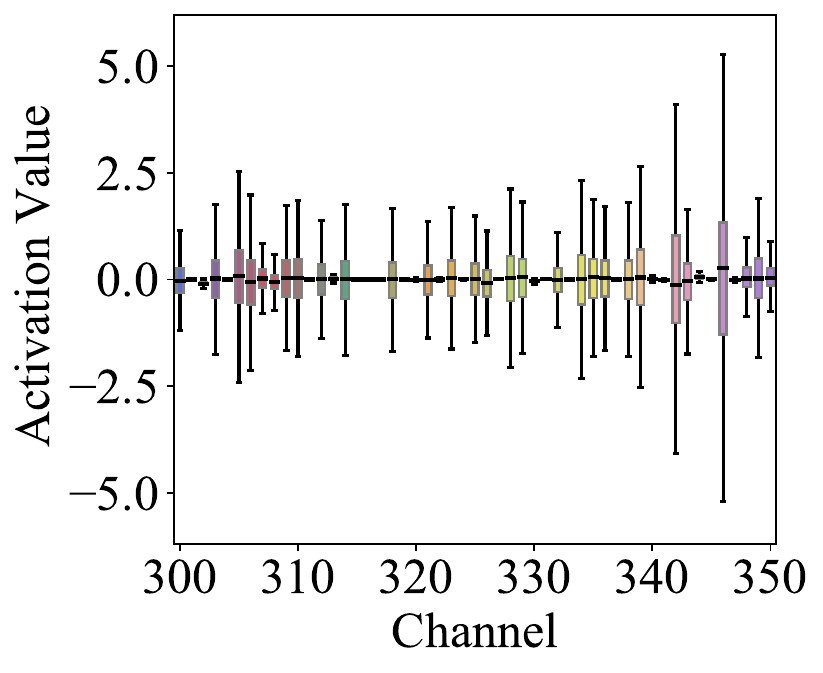}
		\caption{VLE}
		\label{fig:post_layernorm:vle}
	\end{subfigure}%
	\caption{
		Channel-wise distribution of the first block's post-LayerNorm activations in (a) ViT-B/16 and (b) \clipbasesixteen.
		Both models show large range differences across channels.
	}
	\label{fig:post_layernorm}
\end{figure}

\begin{figure}[t]
	\centering
	\includegraphics[width=\linewidth]{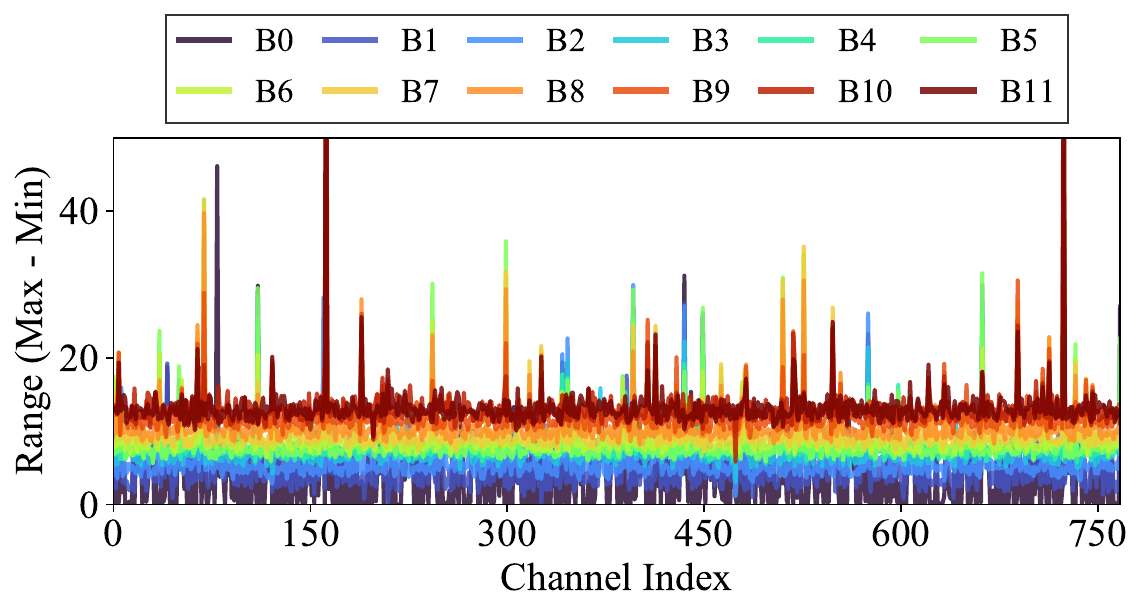}
	\caption{
		Per-channel ranges of post-LayerNorm activations across all blocks of CLIP-B/16.
		Significant inter-channel variation persists throughout the VLE. $B_i$ denotes the $i$-th block.
	}
	\label{fig:post_layernorm_channel}
\end{figure}

\subsection{Calibration Dataset as a Critical Component}
\label{subsec:calib_dataset}
Quantization methods generally rely on a small calibration dataset to estimate or refine quantization parameters.
We refer to the term ``calibration dataset'' in a broad sense, encompassing the samples accessed during calibration or additional adaptation stages (e.g., fine-tuning).
For a task-specific ViT, these samples are naturally drawn from the target dataset.
In contrast, a reusable VLE operates across heterogeneous downstream datasets and VLMs, and lacks a single canonical source that may serve as the calibration dataset.
One possible solution is to calibrate a separate quantized model for each downstream dataset.
However, this defeats the purpose of reusable VLEs, whose goal is to provide a single reusable backbone.

We examine whether the choice of calibration data materially affects VLE quantization.
Figure~\ref{fig:calib_observation} reports the performance of a quantized CLIP-B/16 model under identical quantization settings across 100 stochastic calibration draws from ten datasets.
The resulting performance varies substantially across calibration draws, datasets, and bit widths, with relative gaps reaching up to 53.01\%.
This result shows that calibration data are not merely an implementation detail, but a critical component of VLE quantization.
Based on this observation, we treat the selection of calibration dataset as an explicit part of the VLE quantization problem.
This observation motivates Challenge~1 in Section~\ref{subsec:comparison_difference}, where we show that a calibration dataset should provide broad semantic coverage. 

\section{Quantization Challenges for VLEs}
\label{sec:comparison}
With limited prior exploration, which quantization framework is appropriate for VLEs?
In this section, we demonstrate that VLE quantization inherits two core challenges long studied in ViT settings.
This suggests building upon ViT-based methods.
However, direct adoption is insufficient, as VLEs introduce three additional challenges arising from their reusable and cross-modal nature.

\begin{figure}[t]
	\centering
	\begin{subfigure}[t]{0.49\linewidth}
		\centering
		\includegraphics[width=\linewidth]{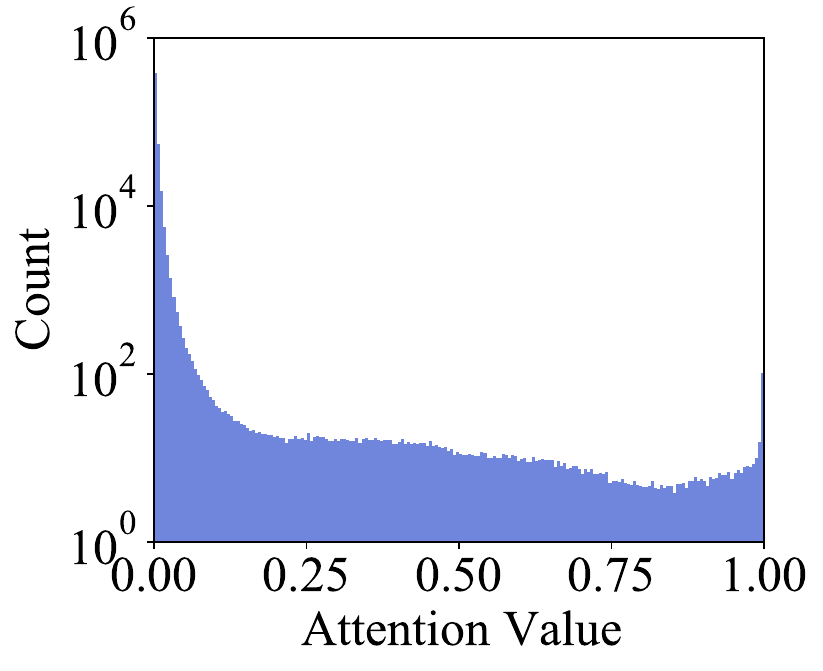}
		\caption{ViT}
		\label{fig:post_softmax:vit}
	\end{subfigure}
	\hfill
	\begin{subfigure}[t]{0.49\linewidth}
		\centering
		\includegraphics[width=\linewidth]{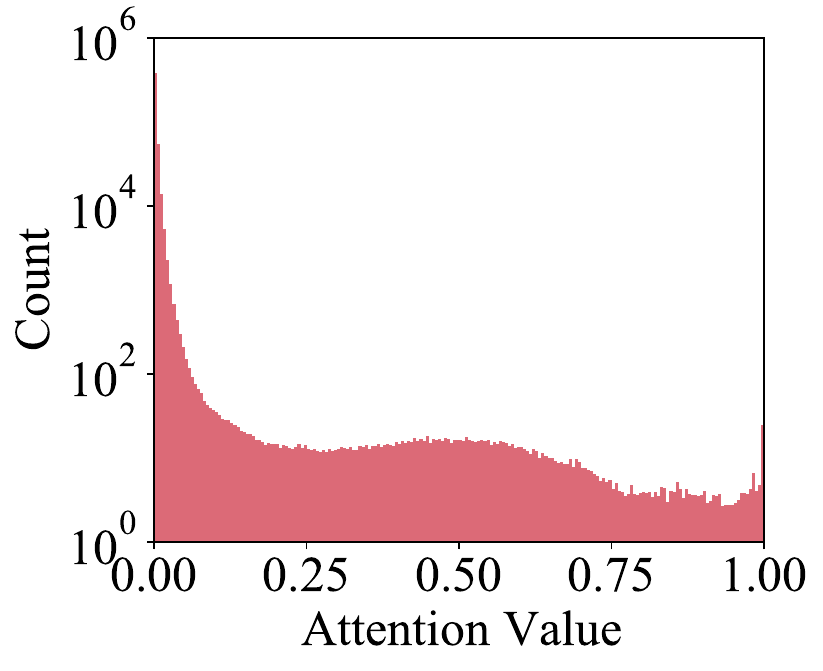}
		\caption{VLE}
		\label{fig:post_softmax:vle}
	\end{subfigure}%
	\caption{
		Histograms of the first block's post-Softmax activations in (a) ViT-B/16 and (b) \clipbasesixteen.
		Both models exhibit similarly skewed distributions concentrated near zero.
	}
	\label{fig:post_softmax}
\end{figure}
%
\begin{figure}[t]
	\centering
	\includegraphics[width=\linewidth]{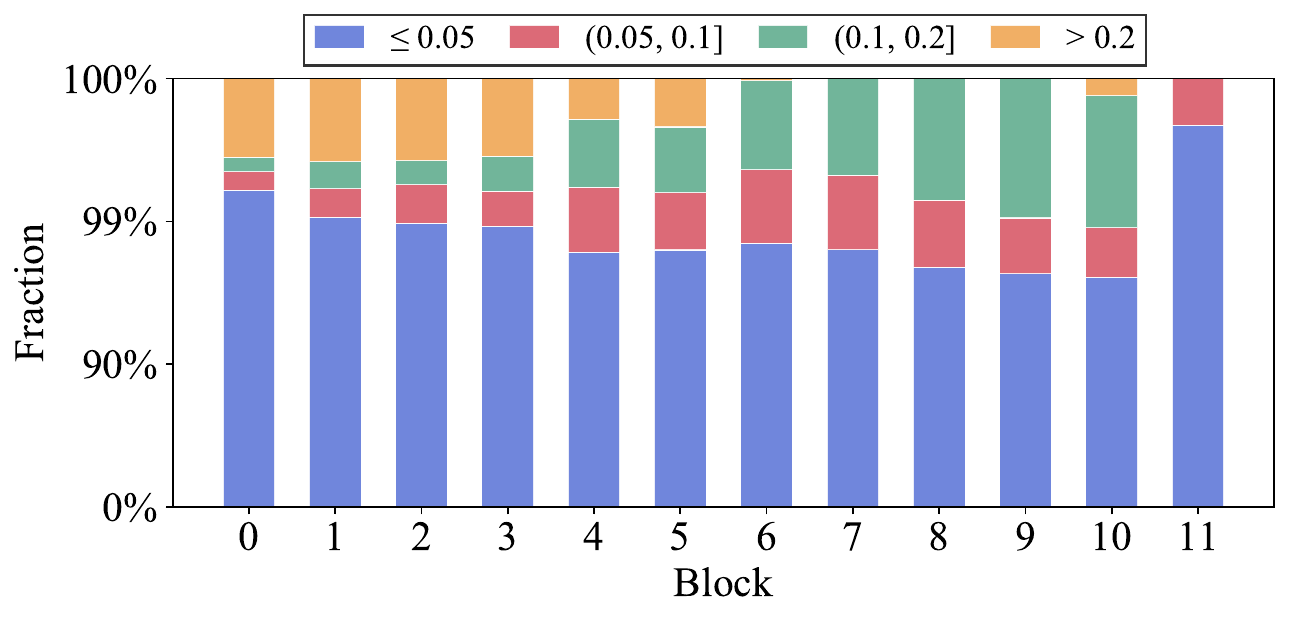}
	\caption{
		Fractions of post-Softmax activations in four value ranges across all blocks of CLIP-B/16.
		The vast majority of activations remain below 0.05 in every block, confirming that the skewed distribution persists throughout the VLE.
	}
	\label{fig:post_softmax_analysis}
\end{figure}

\subsection{Shared Challenges in ViTs and VLEs}
\label{subsec:comparison_similarity}
We examine whether two key challenges in ViT quantization also arise in VLEs.
Our results show that both challenges persist in VLEs.

\smallsection{Inter-channel variation of post-LayerNorm activations}
Prior studies~\cite{PTQ4ViT, APQ-ViT} on ViT quantization have identified severe inter-channel variation in post-LayerNorm activations as a primary challenge.
Such range variance increases quantization error under uniform scaling, motivating techniques such as per-channel quantization~\cite{RepQ-ViT, AdaLog}.
Figure~\ref{fig:post_layernorm} shows that this phenomenon also arises in VLEs.
Both ViT-B/16 and \clipbasesixteen exhibit large differences in activation ranges across channels after LayerNorm.
Figure~\ref{fig:post_layernorm_channel} further shows that this inter-channel variation is not restricted to the first block; it persists across all blocks of \clipbasesixteen.
These observations indicate that VLEs inherit the channel-wise scaling difficulty of ViTs, making channel-aware quantization~\cite{FQ-ViT, LampQ} or reparameterization~\cite{RepQ-ViT, AdaLog} techniques still relevant for VLE quantization.

\smallsection{Power-law distribution of post-Softmax activations}
ViTs exhibit highly skewed post-Softmax activation distributions that follow a power law~\cite{FQ-ViT, AIQViT}.
Such heavy-tailed behavior concentrates most values near zero while leaving a small fraction of outliers with relatively large magnitudes, increasing error in low-bit settings under uniform quantization.
Figure~\ref{fig:post_softmax} presents the histograms of the first block’s post-Softmax activations for (a) ViT-B/16 and (b) \clipbasesixteen, where both models exhibit similarly skewed distributions.
Figure~\ref{fig:post_softmax_analysis} confirms that this skewed distribution persists across all blocks of \clipbasesixteen: the vast majority of post-Softmax activations remain below 0.05 in every block.
Thus, VLEs also inherit the post-SoftMax challenge, making log-base quantization~\cite{APQ-ViT, APHQ-ViT} techniques still relevant for VLE quantization.

\subsection{Additional Challenges for Reusable VLEs}
\label{subsec:comparison_difference}
\begin{figure*}[t]
        \centering
        \begin{subfigure}[t]{0.23\linewidth}
        	\centering
        	\includegraphics[width=\linewidth]{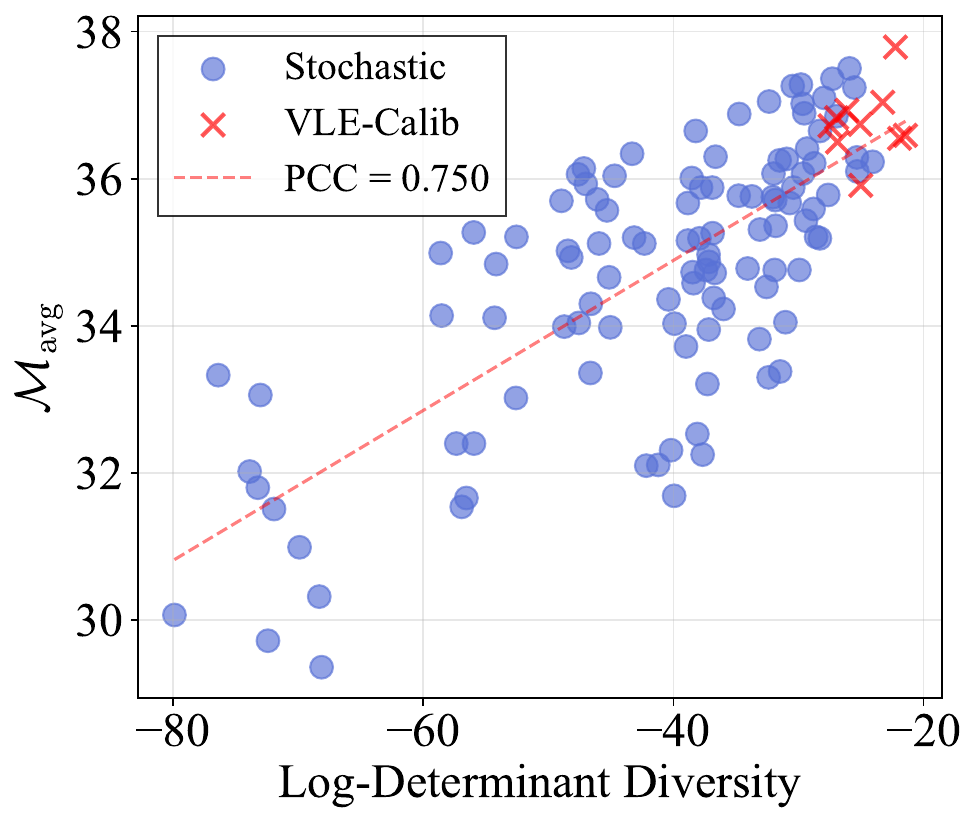}
        	\caption{Calibration dataset coverage}
        	\label{fig:difference:calib}
        \end{subfigure}
        \hfill
         \begin{subfigure}[t]{0.26\linewidth}
        	\centering
        	\includegraphics[width=\linewidth]{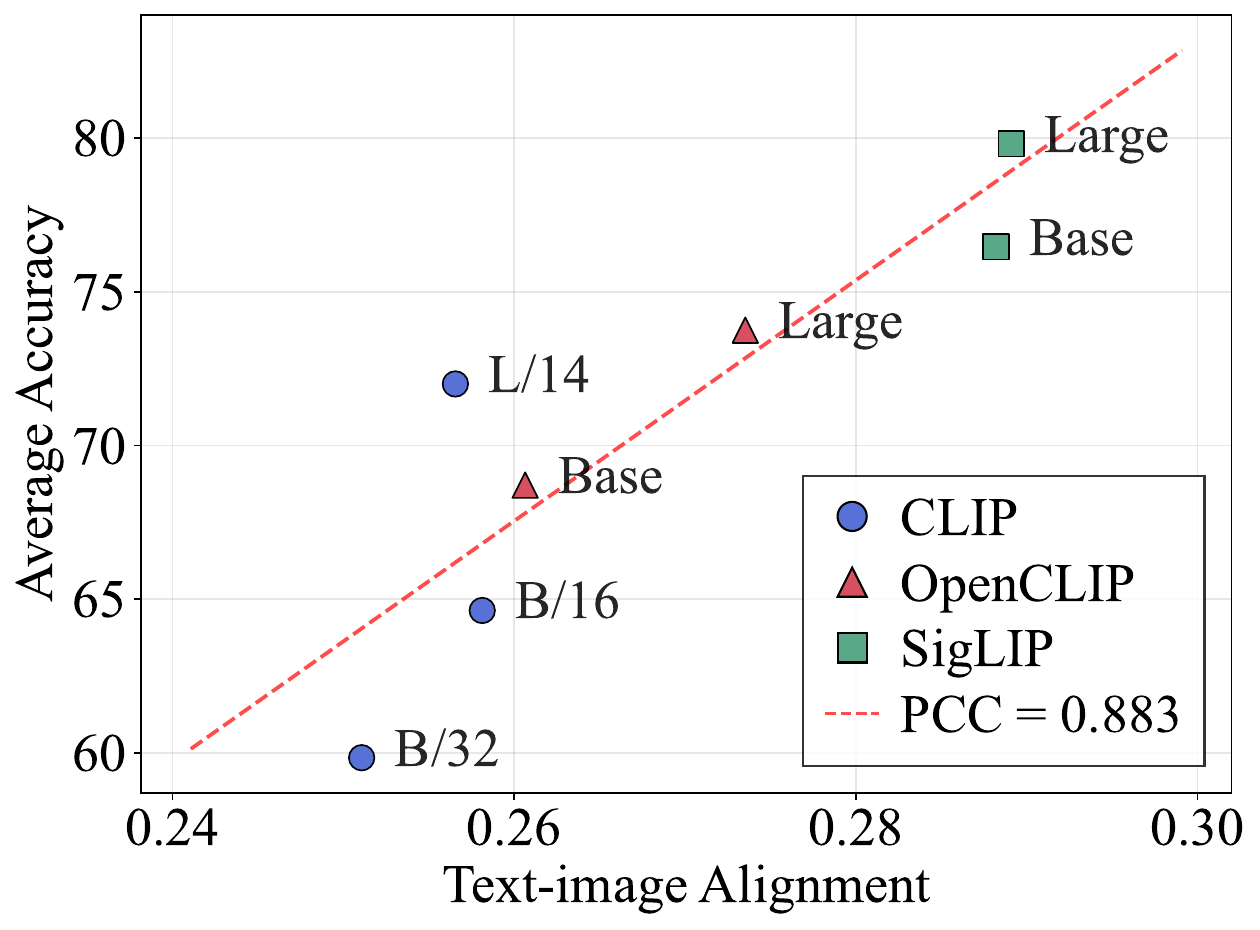}
        	\caption{Cross-modal compatibility}
        	\label{fig:difference:optim}
        \end{subfigure}
        \hfill
        \begin{subfigure}[t]{0.50\linewidth}
        	\centering
        	\includegraphics[width=\linewidth]{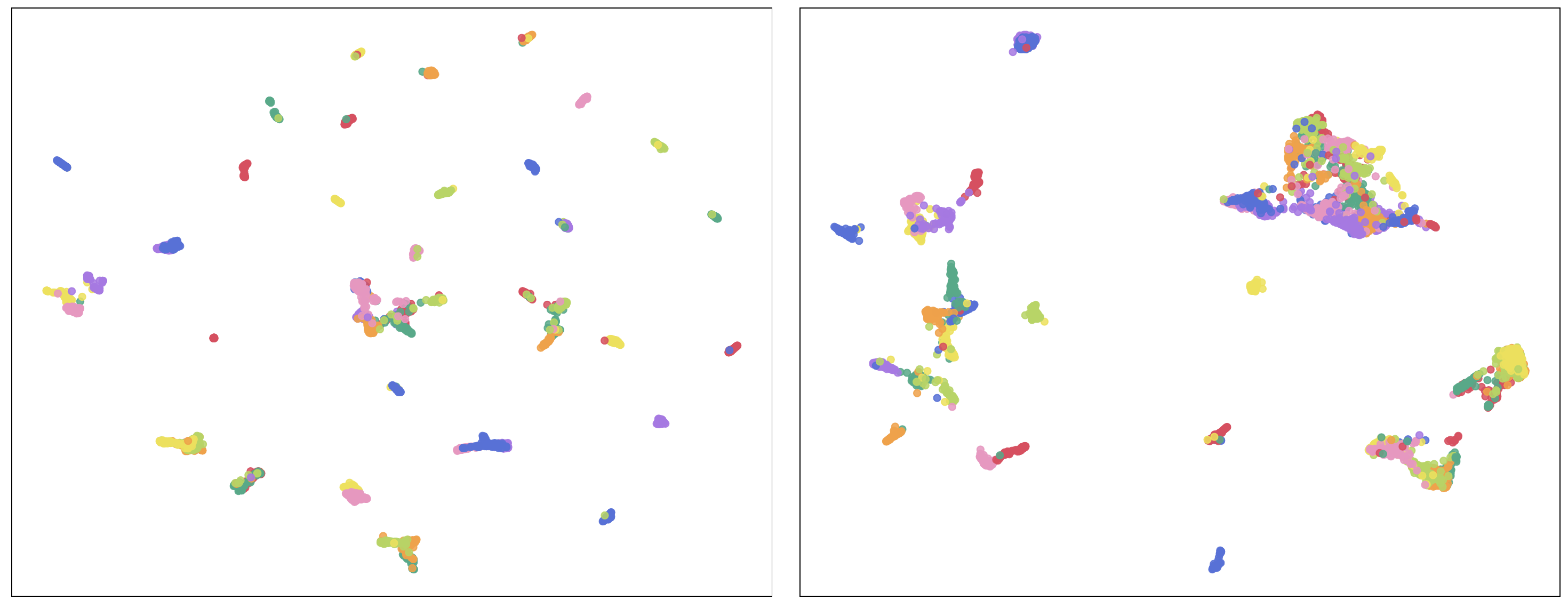}
        	\caption{Representation preservation (ViTs vs. VLEs)}
        	\label{fig:difference:rep}
        \end{subfigure}%
        \caption{
            Three challenges for reusable VLE quantization.
            (a) Calibration subsets with greater embedding diversity yield stronger cross-domain performance.
            (b) VLE performance is strongly associated with cross-modal compatibility between VLEs and paired text encoders.
            (c) Compared with task-specific ViTs (left), VLEs (right) exhibit a more continuous representation space. 
        }
        \label{fig:difference}
\end{figure*}

Given the shared challenges discussed in Section~\ref{subsec:comparison_similarity}, established ViT quantizers provide a natural foundation for VLE quantization.
However, we identify three VLE-specific challenges arising from their reusable and cross-modal nature that remain unaddressed by na\"ively transferring existing ViT quantization methods to VLEs.
Figure~\ref{fig:difference} summarizes the corresponding empirical observations.

\smallsection{Challenge 1: Calibration dataset coverage}
The choice of calibration dataset strongly affects quantized performance, as shown in Section~\ref{subsec:calib_dataset}.
Unlike a task-specific model, a reusable VLE lacks a single downstream domain from which to draw calibration data.
Calibration dataset selection should therefore identify a compact subset that covers diverse semantics in the embedding space.
To examine whether semantic coverage is associated with cross-domain performance, we sample calibration subsets and measure their embedding diversity and resulting cross-domain performance.
Figure~\ref{fig:difference:calib} shows a strong positive correlation between calibration diversity and quantized performance, with a Pearson Correlation Coefficient (PCC) of 0.750.
This result establishes semantic coverage as a useful task-agnostic criterion for calibration-dataset selection.
The corresponding design challenge is to select a semantically diverse calibration dataset under a fixed sample budget.

\smallsection{Challenge 2: Cross-modal compatibility}
Given that VLEs are trained to align with a paired text encoder, preserving this alignment after compression is crucial.
Figure~\ref{fig:difference:optim} plots the performance of seven VLE models as a function of their alignment with the corresponding text encoder $\textModel$.
We measure alignment as the average cosine similarity between the image embedding $\vleEmb = \model(\mathbf{x})$ and the text embedding $\textEmb = \textModel(y)$ for each sample $(\mathbf{x}, y)$.
The alignment and performance demonstrate a strong linear correlation, with a PCC of 0.883.
Our observation is broadly consistent with prior findings that cross-modal representation similarity tends to correlate with performance~\cite{Platonic}.
Taken together, this trend suggests that vision-language alignment may serve as a proxy for overall performance and should be explicitly preserved during quantization.

\smallsection{Challenge 3: Representation preservation}
VLEs are trained for transferable zero-shot tasks, rather than optimizing classification boundaries for a fixed dataset as in standard ViTs.
Consequently, their representation space tends to be more continuous and semantically structured.
Figure~\ref{fig:difference:rep} visualizes the UMAP projection of the [CLS] token representations for ViT-B/16 (left) and \clipbasesixteen (right), computed from 30 samples per class across 50 ImageNet classes.
While ViT forms clearly separated class-wise clusters, VLE exhibits a more connected and smoothly organized embedding space.
Preserving such representation geometry during quantization is therefore critical for maintaining model performance. 

\section{Proposed Method}
\label{sec:method}
\subsection{Overview}
\label{sec:intro:overview}
We propose \textbf{\method}, an accurate quantization method for VLEs.
These are the three main challenges that should be tackled:

\begin{itemize}[leftmargin=6.5mm, itemsep=0mm, topsep=1mm]
    \item[\textbf{C1.}] \textbf{Calibration dataset coverage.}
    Without a single target dataset, a reusable VLE requires calibration data that broadly cover the semantics needed by heterogeneous downstream tasks and VLMs.
    How can we construct a compact calibration dataset with broad semantic coverage under a fixed sample budget?

    \item[\textbf{C2.}] \textbf{Cross-modal compatibility.}
    VLEs are explicitly trained to align with a paired text encoder, and their performance strongly correlates with this compatibility.
    How can we preserve cross-modal compatibility after quantization?

    \item[\textbf{C3.}] \textbf{Representation preservation.}
   A VLE encodes transferable semantics in a continuous representation space vulnerable to quantization.
   How can we preserve the original representation space after quantization?
\end{itemize}

We propose three corresponding ideas to address the challenges:

\begin{itemize}[leftmargin=5.5mm, itemsep=0mm, topsep=1mm]
    \item[\textbf{I1.}] \textbf{Diversity-aware calibration
    	(Section~\ref{subsec:I1}).}
   We select a compact calibration dataset from a candidate pool by maximizing log-determinant coverage over VLE embeddings.
   Maximizing this objective favors semantically diverse samples and improves dataset coverage under a fixed sample budget.

    \item[\textbf{I2.}] \textbf{Vision-language alignment
    (Section~\ref{subsec:I2}).}
   We optimize the contrastive loss $\lossAlign$ to align image embeddings from quantized $\quantModel$ with text embeddings from frozen $\textModel$.
   This compensates for cross-modal misalignment from quantization.

	 \item[\textbf{I3.}] \textbf{Representation distillation
	 (Section~\ref{subsec:I3}).}
	 We minimize the distillation loss $\lossRepr$ to match quantized embeddings from quantized $\quantModel$ to those of the full-precision model $\model$.
	 This anchors the quantized model to the original representation space and reduces quantization-induced representation drift.
\end{itemize}

\begin{figure*}[t]
	\centering
	\includegraphics[width=\linewidth]{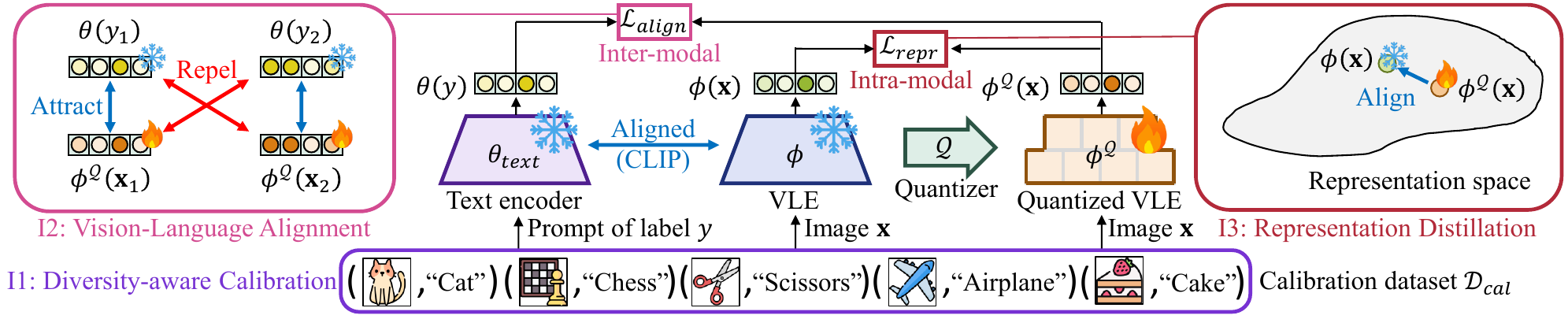}
	\caption{
		Overall architecture of \method.
		Our main ideas are 1) diversity-aware calibration, 2) vision-language alignment, and 3) representation distillation.
		See Section~\ref{sec:method} for details.
	}
	\label{fig:method}
\end{figure*}


\method consists of two stages.
First, \method selects a semantically diverse calibration dataset from a candidate pool to improve calibration dataset coverage.
Given a candidate pool $\mathcal{C}$ and a calibration budget $S$, \method selects $\calibDataset \subseteq \mathcal{C}$ by maximizing semantic coverage in VLE embedding space.
This stage employs the pre-trained VLE only as a feature extractor and does not require access to any evaluation task.
As a result, the selected dataset is not tailored to a single target task, but is intended to cover the heterogeneous semantics needed by a reusable VLE.

Second, \method refines only its quantization parameters through vision-language alignment and representation distillation.
We obtain an initial quantized model $\quantModel$ from quantizer $\quant{\cdot}$, freeze the full-precision VLE $\model$ and the paired text encoder $\textModel$, and update only the quantization parameters of $\quantModel$.
The update is guided by two objectives: alignment loss $\lossAlign$ and representation loss $\lossRepr$.
We formulate the final objective as follows:
\begin{equation*}
        \lossMethod(\quantModel;\model, \textModel)
        = \alpha \lossAlign(\quantModel, \textModel)
        + \beta \lossRepr(\quantModel, \model),
\end{equation*}
where $\alpha, \beta$ are hyperparameters that control the relative strength of two loss terms.
For limited calibration data, we may add weight regularization loss $\lossReg$ to penalize deviations of the quantized weights from their original (see Appendix~\ref{supp:subsec:reg}).
Figure~\ref{fig:method} and Algorithm~\ref{alg:method} depict the overall procedure of \method.
\method is compatible with any quantizer $\quant{\cdot}$ applicable to VLEs~\cite{ERQ, APHQ-ViT, PTQ4ViT}.

\subsection{Diversity-aware Calibration}
\label{subsec:I1}
Motivated by the observations in Sections~\ref{subsec:calib_dataset} and~\ref{subsec:comparison_difference}, we propose a dataset selection strategy that aims to maximize diversity and thereby achieve consistently strong performance.
We formulate calibration dataset selection as a coverage maximization problem in the embedding space.
Specifically, our goal is to select a subset whose representations occupy distinct directions.
From a geometric perspective, this corresponds to maximizing a regularized measure of volume spanned by the selected feature vectors, which is captured by the determinant of their Gram matrix.
We select a calibration subset $\calibDataset$ of size $S$ from candidate pool $\candidateSet$:
%
\begin{equation*}
	\max_{\calibDataset \subseteq \candidateSet,\;|\calibDataset| = S}{\log \det\left(\mathbf{I} + \lambda \mathbf{K}_{\calibDataset}\right)},
\end{equation*}
where $\mathbf{K}$ denotes the cosine-similarity matrix with entries $\mathbf{K}_{ij} = \vleEmb_i^\top \vleEmb_j$, $\vleEmb_i$ denotes the normalized VLE embedding of sample $\mathbf{x}_i$, $\mathbf{I}$ is the identity matrix, and $\lambda > 0$ is a fixed kernel-scaling coefficient.
Identity term $\mathbf{I}$ provides a regularized volume measure and prevents degeneracy when embeddings are highly correlated.
The resulting problem is a combinatorial optimization that is NP-hard in general.
Yet, the determinant-based objective is monotone submodular,
enabling efficient approximation.
Viewing through the lens of Determinantal Point Processes (DPPs), we adopt Maximum A Posteriori (MAP) inference to construct diverse subsets~\cite{DPP}.
We formulate the algorithm of this selection process in Algorithm~\ref{alg:calib_method}.

\subsection{Vision-Language Alignment}
\label{subsec:I2}
%
Given the strong correlation between alignment and performance, we aim to maintain high alignment with the text encoder after quantization, thereby reducing performance degradation.
To achieve this, we propose an alignment-preserving objective $\lossAlign$.
This objective is conceptually consistent with the training objective of VLEs, which maximizes the agreement between paired image and text embeddings.
As quantization $\quant{\cdot}$ shifts the model away from local optimum, minimizing the same objective guides the quantized model back towards the original solution.
Accordingly, we employ a CLIP-style contrastive loss as $\lossAlign$.
Given a batch $\{(\mathbf{x}_i, y_i)\}_{i=1}^{B}$ of image-text pairs of size $B$, the alignment loss
%
\begin{equation*}
	\lossAlign
	=
	\frac{1}{2B}
	\sum_{i=1}^{B}
	\Big[
	- \log
	\frac{\exp(\vleQuantEmb_i^\top \textEmb_i / \tau)}
	{\sum_{j=1}^{B} \exp(\vleQuantEmb_i^\top \textEmb_j / \tau)}
	-
	\log
	\frac{\exp(\textEmb_i^\top \vleQuantEmb_i / \tau)}
	{\sum_{j=1}^{B} \exp(\textEmb_i^\top \vleQuantEmb_j / \tau)}
	\Big],
\end{equation*}
where $\vleQuantEmb_i$ is the image embedding from $\quantModel$, $\textEmb_i$ is the corresponding text embedding from $\textModel$, and $\tau$ is a temperature hyperparameter.
Alternative objectives such as pairwise sigmoid~\cite{SigLIP} or ranking-based losses~\cite{RankCLIP} are also applicable.
However, the contrastive formulation most directly reflects the alignment objective.

\subsection{Representation Distillation}
\label{subsec:I3}
We aim to preserve the original embedding geometry of VLEs after quantization, thereby maintaining transferable semantic structure.
To achieve this, we propose a representation distillation objective $\lossRepr$.
Embedding geometry is defined by the positions of individual representations in a continuous vector space, and quantization perturbs these positions from full-precision embeddings $\vleEmb$ to their quantized counterparts $\vleQuantEmb$.
Restoring the geometry therefore reduces to a point-wise regression toward full-precision embeddings.
We define $\lossRepr$ to directly penalize the deviation between $\vleQuantEmb$ and $\vleEmb$.
Given a batch of images $\{\mathbf{x}_i\}_{i=1}^{B}$ of size $B$, the representation loss
\begin{equation*}
	\lossRepr
	=
	\frac{1}{B}
	\sum_{i=1}^{B}
	\left\|
	\vleQuantEmb_i - \vleEmb_i
	\right\|_2^2,
\end{equation*}
where $\vleQuantEmb_i$ and $\vleEmb_i$ denote the image embeddings of image $\mathbf{x}_i$ from models $\quantModel$ and $\model$, respectively.
While $\lossAlign$ preserves cross-modal alignment, $\lossRepr$ maintains intra-modal geometry, complementing each other during refinement.

\begin{table*}[t]
	\centering
	\caption{
		Quantization accuracy $\metricOne{\cdot}$ [\%] of \clipbasesixteen model across different bit-widths and datasets.
		W$B$A$B$ indicates that weights and activations are both quantized to $B$ bits.
		Note that \method achieves the highest performance.
	}
	\setlength{\tabcolsep}{9pt}
	\renewcommand{\arraystretch}{0.8}
	\resizebox{\linewidth}{!}{
		\begin{tabular}{lccccccccccc>{\columncolor[rgb]{0.9, 0.9, 0.9}}c}
			\hline
			\toprule
			Method & W/A &
			\oxfordpetsShort$^*$ & \eurosatShort$^*$ &
			\ucfShort$^*$ & \caltechShort$^*$ &
			\dtd & \fgvcShort$^*$ &
			\foodShort$^*$ & \flowersShort$^*$ &
			\stanfordcarsShort$^*$ & \imagenetShort$^*$ &
			Avg. \\
			\midrule
			Full Precision & 32/32 &
			86.67 & 48.41 & 66.75 & 93.35 & 44.27 & 23.97 & 85.23 & 69.63 & 60.34 & 67.64 & 64.63 \\
			\midrule
			RTN~\cite{RTN} & \multirow{6}{*}{6/6} &
			56.88 & 24.22 & 33.15 & 67.95 & 24.41 & 7.44 & 48.01 & 28.83 & 24.44 & 33.66 & 34.90 \\
			OPTQ~\cite{OPTQ} &  & 73.51 & 36.98 & 42.26 & 77.95 & 37.47 & 17.28 & 58.96 & 39.17 & 39.76 & 42.22 & 46.56 \\
			RepQ-ViT~\cite{RepQ-ViT} & &
			76.23 & 37.89 & 48.43 & 84.34 & 38.18 & 16.50 & 62.88 & 43.16 & 40.52 & 48.01 & 49.61 \\
			ERQ~\cite{ERQ} &  &
			78.69 & 40.14 & 54.35 & 88.40 & 43.03 & 18.33 & 66.94 & 50.47 & 43.69 & 58.24 & 54.23 \\
			AdaLog~\cite{AdaLog} &  &
			\underline{84.63} & \underline{47.07} & \underline{63.49} & \underline{90.67} & \underline{43.14} & \underline{20.67} & \underline{80.55} & \underline{64.72} & \underline{55.50} & \underline{61.83} & \underline{61.23} \\
			\textbf{\method} &  & \textbf{85.36} & \textbf{51.58} & \textbf{65.56} & \textbf{92.21} & \textbf{44.92} & \textbf{21.42} & \textbf{83.02} & \textbf{68.01} & \textbf{57.68} & \textbf{65.61} & \textbf{63.54} \\
			\midrule
			RTN~\cite{RTN} & \multirow{6}{*}{4/4} &
			3.98 & 7.28 & 1.24 & 4.46 & 2.48 & 1.44 & 1.51 & 2.03 & 0.51 & 0.21 & 2.51 \\
			OPTQ~\cite{OPTQ} &  &
			4.69 & 8.20 & 1.37 & 4.99 & 3.90 & 1.44 & 1.42 & 1.66 & 0.72 & 0.27 & 2.87 \\
			RepQ-ViT~\cite{RepQ-ViT} & &
			33.74 & 13.96 & 15.15 & 41.05 & 23.23 & 4.02 & 20.95 & 17.86 & 4.40 & 12.26 & 18.66 \\
			ERQ~\cite{ERQ} &  &
			36.80 & 22.43 & 22.81 & 60.61 & 24.35 & 5.22 & 24.99 & \underline{19.73} & 7.83 & 20.32 & 24.51 \\
			AdaLog~\cite{AdaLog} &  &
			\underline{42.27} & \underline{24.25} & \underline{27.41} & \underline{63.53} &	\underline{26.48} & \underline{5.52} & \underline{26.75} & 19.57 &	\underline{8.44} & \underline{23.00} & \underline{26.74} \\
			\textbf{\method} &  & \textbf{63.10} & \textbf{25.37} & \textbf{37.43} & \textbf{64.10} & \textbf{31.38} & \textbf{7.41} & \textbf{43.38} & \textbf{28.42} & \textbf{12.67} & \textbf{32.51} & \textbf{34.58} \\
			\bottomrule
			\hline
			\multicolumn{13}{l}{
				\small
				* \oxfordpetsShort: \oxfordpets,
				\eurosatShort: \eurosat,
				\ucfShort: \ucf,
				\caltechShort: \caltech,
				\fgvcShort: \fgvc,
				\foodShort: \food,
				\flowersShort: \flowers,
				\stanfordcarsShort: \stanfordcars,
				\imagenetShort: \imagenet.
			}
		\end{tabular}
	}
	\label{tab:q1:target}
\end{table*}

\subsection{Complexity Analysis}
\label{sec:method:complexity}

We analyze the additional computational cost introduced by \method beyond the chosen base quantizer $\quant{\cdot}$, where $N$ represents the size of the candidate pool ($N=|\mathcal{C}|$).
\begin{theorem}[Additional Time Complexity of \method]
	\label{thm:thm1}
	Given the inference complexity $O(T_{\model})$ of VLE $\model$,
	the additional time complexity of \method is $O(N^2 + N T_{\model})$.
\end{theorem}
\begin{proof}
	Refer to Appendix~\ref{supp:subsec:proof}.
\end{proof}

Theorem~\ref{thm:thm1} shows that the additional cost of \method is determined mainly by the candidate pool size $N$.
Consistent with this analysis, our runtime analysis in Section~\ref{subsec:q4} with $N=50{,}000$ shows that \method adds only a small overhead to the total quantization time while providing substantial accuracy gains. 

\section{Experiments}
\label{sec:experiment}
We perform experiments to answer the following questions.

\begin{itemize}[leftmargin=6.3mm, itemsep=0mm, topsep=0mm]
    \item[\textbf{Q1.}] \textbf{Intra-domain fidelity and cross-domain generalization (Section \ref{subsec:q1}).}
        How accurate are quantized VLEs across in-domain $\metricOne{\cdot}$ and cross-domain $\metricMulti{\cdot}$ evaluations?

    \item[\textbf{Q2.}] \textbf{Multi-modal integration capability (Section \ref{subsec:q2}).}
		How effectively does \method preserve multi-modal integration capability $\metricVLM{\cdot}$ of VLEs when deployed within VLMs?

    \item[\textbf{Q3.}] \textbf{Effect of calibration budget (Section \ref{subsec:q3}).}
        How does the quantized performance vary with the calibration budget across samples and iterations?

   \item[\textbf{Q4.}] \textbf{Runtime analysis (Section \ref{subsec:q4}).}
       How efficient is \method with respect to the additional runtime overhead?

    \item[\textbf{Q5.}] \textbf{Ablation study (Section \ref{subsec:q5}).}
    	How essential are \method's components to quantization accuracy, and how sensitive is its performance to $\alpha$ and $\beta$?

	\item[\textbf{Q6.}] \textbf{Application to Different Quantizers (Section \ref{subsec:q6}).}
		How effectively does \method improve the performance of different baseline quantizers?
\end{itemize}

\subsection{Experimental Setup}
\label{subsec:setup}

\smallsection{Setup}
We assess the top-1 accuracy of quantization models across ten classification datasets:
\oxfordpets~\cite{OxfordPets},
\eurosat~\cite{EuroSAT},
\dtd~\cite{DTD},
\ucf~\cite{UCF101},
\caltech~\cite{Caltech101},
\fgvc~\cite{FGVCAircraft},
\flowers~\cite{Flowers102},
\food~\cite{Food101},
\stanfordcars~\cite{StanfordCars},
and \imagenet~\cite{ImageNet}.
For VLM experiments, we evaluate models on the \mmbench, \scienceqa, and \textvqa datasets.
The original URLs and setup instructions for each dataset are provided in the \texttt{eval.md} file within our code.

We evaluate \method against five competitors (RTN~\cite{RTN}, OPTQ~\cite{OPTQ}, RepQ-ViT~\cite{RepQ-ViT}, ERQ~\cite{ERQ}, and AdaLog~\cite{AdaLog}) across seven models of varying sizes from CLIP~\cite{CLIP}, OpenCLIP~\cite{OpenCLIP}, and SigLIP~\cite{SigLIP}.
For VLMs, we consider \llavaseven, \llavathirteen~\cite{LLaVAoneFive}, and \qwentwofivethree~\cite{Qwen25VL} models.
We exploit the same calibration set selected by following diversity-aware calibration (I1 of \method) for ViT-based baselines.
This is because existing ViT quantizers do not prescribe calibration selection for reusable VLEs, and arbitrary calibration data may produce highly variable performance.

\smallsection{Hyperparameters}
We conduct a grid search to validate hyperparameters, and select the set with the best performance.
We form a 10K-image validation set from ImageNet~\cite{ImageNet} training images excluded from the calibration pool (10 images per class).
ImageNet is widely adopted and yields stable performance; we therefore select hyperparameters on this set and keep the values fixed.
The searched hyperparameter ranges for \method is as follows: $\alpha$ [0, 0.0001, 0.001, 0.01, 0.1], $\beta$ [0, 1, 10, 100, 1000], learning rate [1e-4, 1e-5, 1e-6], and number of epochs [10, 20, 30, 40, 50].
We select $\lambda$ as $10^6$ for stability.
Also, we set the temperature $\tau$ of alignment loss $\lossAlign(\cdot)$ as 0.07 following CLIP~\cite{CLIP}.
For competitors, we search within the range described in each paper.

\smallsection{Implementation details and machine}
We follow the settings from prior ViT works~\cite{RepQ-ViT, AdaLog, APHQ-ViT, EfficientQAT} for fair comparison.
The calibration dataset size is 1,024 unless otherwise specified.
Batch size is set to 32 during calibration and 200 during evaluation.
We adopt Adam~\cite{Adam} optimizer for the update of \method.
For the other methods, we reproduce them based on their open-source codes.
Activation quantization for weight-only quantization methods is performed with RTN~\cite{RTN}.
All experiments are done at a workstation with Intel Xeon Gold 6338 and NVIDIA A100 80GB.

\begin{table}[t]
	\centering
	\caption{
		Average accuracy $\metricMulti{\cdot}$ [\%] of seven different VLE models.
		\method demonstrates consistent improvements across various models and bit-widths.
	}
	\setlength{\tabcolsep}{2pt}
	\renewcommand{\arraystretch}{0.9}
	\resizebox{\linewidth}{!}{
		\begin{tabular}{lccccccccc}
			\hline
			\toprule
			\multirow{2}[3]{*}{Method} & \multirow{2}[3]{*}{W/A} &
			\multicolumn{3}{c}{\clip~\cite{CLIP}} &
			\multicolumn{2}{c}{\openclip~\cite{OpenCLIP}} &
			\multicolumn{2}{c}{\siglip~\cite{SigLIP}} &
			\multirow{2}[3]{*}{\makecell{\cellcolor[rgb]{0.9,0.9,0.9}Avg.}} \\
			\cmidrule(lr){3-5}
			\cmidrule(lr){6-7}
			\cmidrule(lr){8-9}
			& & \basethirtytwo & \basesixteen & \largefourteen & \openclipbaseShort & \opencliplargeShort & \siglipbaseShort & \sigliplargeShort & \\
			\midrule
			Full Precision & 32/32 & 59.84 & 64.63 & 72.00 & 68.71 & 73.75 & 76.46 & 79.81 & \cellcolor[rgb]{0.9,0.9,0.9} 70.74 \\
			\midrule
			RTN~\cite{RTN} & \multirow{6}{*}{6/6} &
			42.50 & 34.90 & 48.48 & 31.23 & 38.84 & 59.61 & 75.01 &  \cellcolor[rgb]{0.9,0.9,0.9}47.22 \\
			OPTQ~\cite{OPTQ} & & 49.43 & 46.56 & 64.35 & 43.65 & 67.82 & 68.66 & 77.14 & \cellcolor[rgb]{0.9,0.9,0.9}59.66 \\
			RepQ-ViT~\cite{RepQ-ViT} & &
			56.93 & 49.61 & 67.87 & 65.44 & 72.05 & 61.74 & 79.08 & \cellcolor[rgb]{0.9,0.9,0.9}64.67 \\
			ERQ~\cite{ERQ} &  &
			57.26 & 54.23 & 69.39 & 66.16 & 72.09 & 75.08 & \underline{79.26} & \cellcolor[rgb]{0.9,0.9,0.9}67.64  \\
			AdaLog~\cite{AdaLog} &  &
			\underline{57.33} & \underline{61.23} & \underline{70.06} & \underline{66.26} & \underline{72.32} & \underline{75.22} & 78.98	 & \cellcolor[rgb]{0.9,0.9,0.9}\underline{68.77} \\
			\textbf{\method} &  & \textbf{58.13} & \textbf{63.54} & \textbf{70.27} & \textbf{66.59} & \textbf{72.79} & \textbf{75.81} & \textbf{79.31} & \cellcolor[rgb]{0.9,0.9,0.9}\textbf{69.49} \\
			\midrule
			RTN~\cite{RTN} & \multirow{6}{*}{4/4} &
			3.86 & 2.51 & 2.97 & 3.06 & 2.57 & 4.38 & 6.57 &  \cellcolor[rgb]{0.9,0.9,0.9}3.70 \\
			OPTQ~\cite{OPTQ} & &
			9.30 & 2.87 & 4.59 & 9.82 & 4.39 & 6.81 & 17.38 & \cellcolor[rgb]{0.9,0.9,0.9}7.88 \\
			RepQ-ViT~\cite{RepQ-ViT} & &
			17.53 & 18.66 & 19.77 & 11.83 & 38.39 & 44.16 & 66.55 & \cellcolor[rgb]{0.9,0.9,0.9}30.98 \\
			ERQ~\cite{ERQ} &  &
			27.58 & 24.51 & 32.40 & 36.17 & 44.19 & 58.18 & 71.84 &	\cellcolor[rgb]{0.9,0.9,0.9}42.12 \\
			AdaLog~\cite{AdaLog} &  &
			\underline{36.68} & \underline{26.74} &	\underline{50.34} &	\underline{38.56} &	\underline{44.76} & \underline{59.24} &  \underline{72.59} & \cellcolor[rgb]{0.9,0.9,0.9}\underline{46.99} \\
			\textbf{\method} &  & \textbf{37.74} & \textbf{34.58} & \textbf{54.31} & \textbf{39.46}  & \textbf{49.10} & \textbf{60.51}  & \textbf{73.35} & \cellcolor[rgb]{0.9,0.9,0.9}\textbf{49.86} \\
			\bottomrule
			\hline
		\end{tabular}
	}
	\label{tab:q1:average}
\end{table}

\subsection{Intra-domain Fidelity and Cross-domain Generalization (Q1)}
\label{subsec:q1}
We evaluate the quantization performance of \method from intra-domain $\metricOne{\cdot}$ and cross-domain $\metricMulti{\cdot}$ perspectives.

\smallsection{Intra-domain fidelity $\metricOne{\cdot}$}
Table~\ref{tab:q1:target} shows the intra-domain top-1 accuracy $\metricOne{\cdot}$ of \clipbasesixteen across ten benchmarks under 4-bit and 6-bit settings.
We have two observations from the results.
First, \method consistently outperforms prior techniques across diverse datasets and quantization bits.
In particular, the average improvement over the best competing method reaches up to 7.84\%p.
Second, methods originally developed for LLMs (RTN~\cite{RTN} and OPTQ~\cite{OPTQ}) suffer from accuracy drops when directly applied to VLEs.
This result aligns with our analysis in Section~\ref{subsec:comparison_similarity}, highlighting that VLEs inherit the structural properties of ViTs.

\smallsection{Cross-domain generalization $\metricMulti{\cdot}$}
Table~\ref{tab:q1:average} reports the average cross-domain accuracy $\metricMulti{\cdot}$ across seven VLE backbones under 4-bit and 6-bit settings.
We observe that \method consistently achieves the highest average performance across different models and bit-widths.
Notably, methods originally designed for LLMs show unstable behavior across backbones, indicating limited robustness in preserving cross-domain transferability.
The performance gap becomes more pronounced in the 4-bit regime.
These results indicate that \method better preserves visual representations under aggressive quantization, yielding up to 2.87\%p average improvement over the strongest baseline.

\subsection{Multi-modal Integration Capability (Q2)}
\label{subsec:q2}
%
\begin{table}[t]
	\centering
	\caption{
		Average task accuracy $\metricVLM{\cdot}$ [\%] for \llavaonefive (\llavaShort)~\cite{LLaVAoneFive} and \qwentwofive (\qwentwofiveShort)~\cite{Qwen25VL} models when only the visual encoder is quantized.
		\method maintains multi-modal integration more robustly compared to competitors.
	}
	\setlength{\tabcolsep}{8pt}
	\renewcommand{\arraystretch}{0.8}
	\resizebox{\linewidth}{!}{
		\begin{tabular}{lcccc>{\columncolor[rgb]{0.9, 0.9, 0.9}}c}
			\hline
			\toprule
			Method & W/A &
			\llavasevenShort &
			\llavathirteenShort &
            \qwentwofivethreeShort &
            Avg. \\
			\midrule
			Full Precision & 32/32 & 63.99 & 67.24 & 78.56 & 69.93 \\
			\midrule
			RTN~\cite{RTN} & \multirow{6}{*}{6/6} & 53.64 & 57.15 & 62.56 & 57.78 \\
			OPTQ~\cite{OPTQ} & & 60.03 & 63.75 & 73.46 & 65.74 \\
			RepQ-ViT~\cite{RepQ-ViT} & & 62.44 & 65.76 & 74.52 & 67.57 \\
			ERQ~\cite{ERQ} & & \underline{63.08} & 66.55 & 75.00 & 68.21 \\
			AdaLog~\cite{AdaLog} & & 63.07 & \underline{66.83} & \underline{75.01} & \underline{68.30} \\
			\textbf{\method} & & \textbf{63.21} & \textbf{66.91} & \textbf{75.30} & \textbf{68.47} \\
			\midrule
			RTN~\cite{RTN} & \multirow{6}{*}{4/4} & 40.64 & 43.65 & 42.59 & 42.30 \\
			OPTQ~\cite{OPTQ} & &  44.19 & 47.61 & 50.79 & 47.53 \\
			RepQ-ViT~\cite{RepQ-ViT} & & 46.49 & 48.65 & 52.35 & 49.16 \\
			ERQ~\cite{ERQ} & & 47.86 & 50.14 & 53.59 & 50.53 \\
			AdaLog~\cite{AdaLog} & & \underline{53.58} & \underline{56.67} & \underline{54.02} & \underline{54.76} \\
			\textbf{\method} & & \textbf{55.15} & \textbf{58.06} & \textbf{55.13} & \textbf{56.11} \\
			\bottomrule
			\hline
		\end{tabular}
	}
	\label{tab:q2}
\end{table}

Beyond standalone VLE evaluation, we further investigate whether the quantized VLE maintains its effectiveness when integrated into a VLM.
Table~\ref{tab:q2} reports the average of $\metricVLM{\cdot}$ for \llavaseven, \llavathirteen~\cite{LLaVAoneFive}, and \qwentwofive~\cite{Qwen25VL} models on \scienceqa~\cite{ScienceQA}, \mmbench~\cite{MMBench}, and \textvqa~\cite{TextVQA} datasets when only the visual encoder is quantized.
We observe that \method consistently achieves the highest accuracy across all datasets and bit-widths, with up to 1.57\%p average improvement over the strongest baseline.
These results indicate that preserving visual representation quality during quantization is crucial for maintaining cross-modal alignment not only for VLEs but also at the VLM level.

\begin{figure}[t]
	\centering
	\centering
	\begin{subfigure}[t]{0.48\linewidth}
		\centering
		\includegraphics[width=\linewidth]{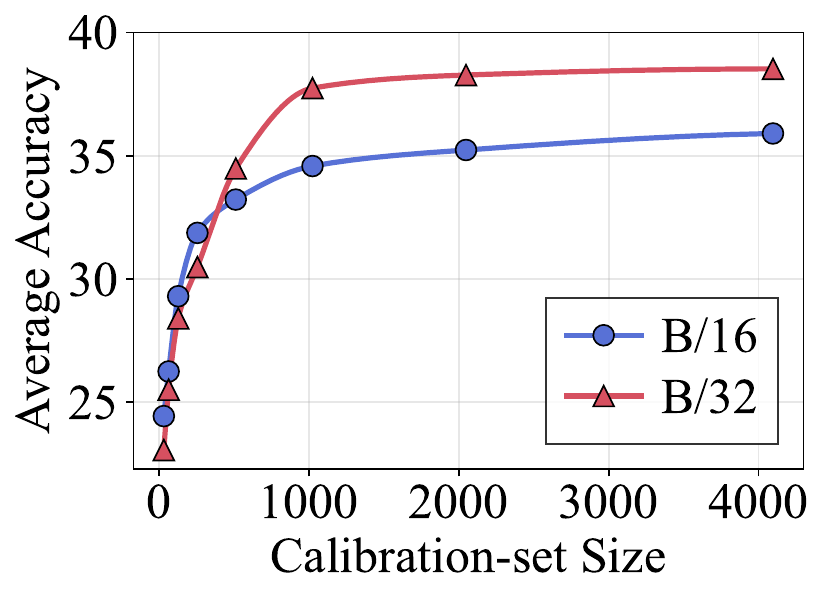}
		\caption{Calibration dataset size}
		\label{fig:calib_budget:samples}
	\end{subfigure}
	\hfill
	\begin{subfigure}[t]{0.48\linewidth}
		\centering
		\includegraphics[width=\linewidth]{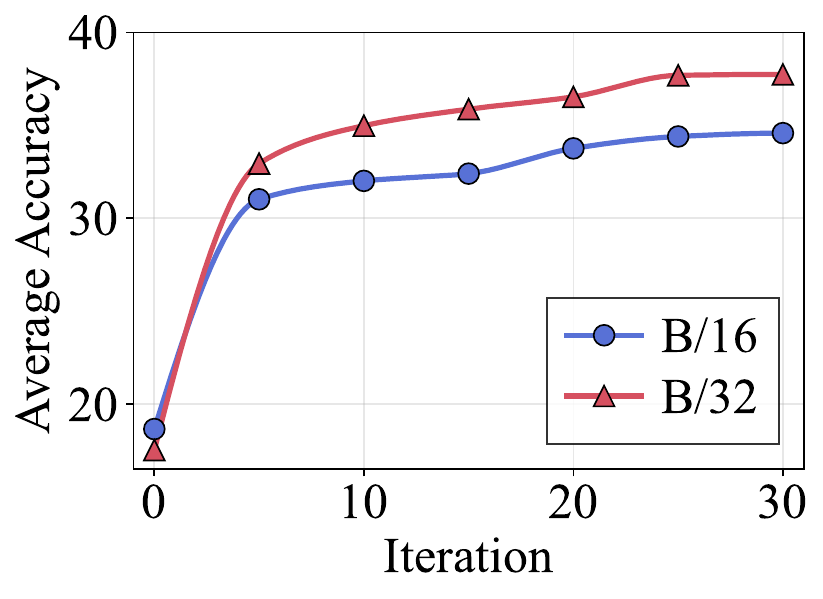}
		\caption{Iteration counts}
		\label{fig:calib_budget:runtime}
	\end{subfigure}%
	\caption{
		Effect of calibration budget on quantization accuracy.
		See Section~\ref{subsec:q3} for details.
	}
	\label{fig:calib_budget}
\end{figure}

\subsection{Effect of Calibration Budget (Q3)}
\label{subsec:q3}
Quantization accuracy varies substantially with the calibration budget during optimization.
We analyze the impact of dataset size and iteration count on quantized performance.

\smallsection{Number of calibration samples}
Figure~\ref{fig:calib_budget:samples} presents the 4-bit cross-domain accuracy $\metricMulti{\cdot}$ of \clipbasesixteen and \clipbasethirtytwo models while doubling the calibration dataset size $S$ from 32 to 4,096.
We observe that larger calibration datasets lead to higher quantization accuracy.
The improvement is substantial at small calibration budgets, whereas the incremental gains gradually diminish beyond roughly 1,000 images.
We therefore set $S=1{,}024$ for all datasets to balance the trade-off between efficiency and performance.

\smallsection{Calibration iterations}
Figure~\ref{fig:calib_budget:runtime} shows the 4-bit cross-domain accuracy $\metricMulti{\cdot}$ of \clipbasesixteen and \clipbasethirtytwo models as the number of calibration iterations increases from 0 to 30.
We have two observations from the results.
First, noticeable performance gains occur at early stages, where a small number of iterations already yield large improvements.
This observation supports our motivation that maintaining inter-modal alignment is a key factor for improving quantized performance.
Second, both models converge near 30 iterations.
The saturation likely arises because only the quantization parameters are updated with a small calibration dataset.

\begin{figure}[t]
	\centering
	%
	\begin{minipage}[t]{0.55\linewidth}
		\vspace{0mm}
		\centering
		\includegraphics[width=\linewidth]{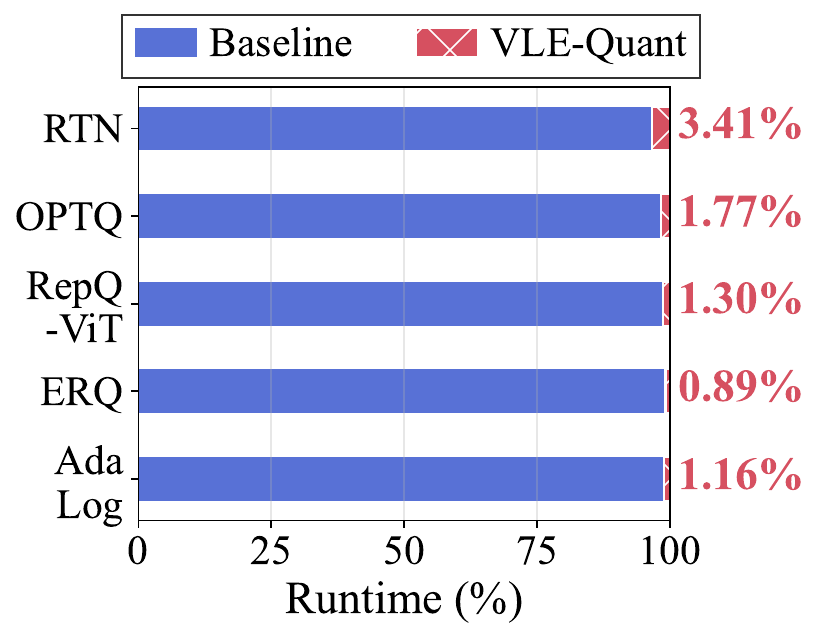}
		\captionof{figure}{
				Runtime analysis.
				\method adds marginal overhead.
		}
		\label{fig:runtime}
	\end{minipage}
		%
	\hfill
		%
	\begin{minipage}[t]{0.4\linewidth}
	\vspace{0mm}
	\centering
	\renewcommand{\arraystretch}{0.85}
		\captionof{table}{
			Ablation study.
			All components enhance the performance.
		}
		\setlength{\tabcolsep}{2mm}
		\resizebox{\linewidth}{!}{
			\begin{tabular}{
					>{\centering\arraybackslash}p{3mm}
					>{\centering\arraybackslash}p{3mm}
					>{\centering\arraybackslash}p{3mm}
					c}
				\hline
				\toprule
				I1 & I2 & I3 & Acc. [\%] \\
				\midrule
				\multicolumn{3}{c}{Baseline} & 6.50 \\
				\midrule
				& \gcmark & & 8.03 \\
				& & \gcmark & 10.95 \\
				& \gcmark & \gcmark & 11.92 \\
				\gcmark & & & 18.66 \\
				\gcmark & \gcmark & & 27.79 \\
				\gcmark & & \gcmark & 31.91 \\
				\gcmark & \gcmark & \gcmark & \textbf{34.58} \\
				\bottomrule
				\hline
			\end{tabular}
		}
		\label{tab:ablation}
	\end{minipage}
	%
\end{figure}
		
%
\begin{figure}[t]
	\centering
	\includegraphics[width=0.9\linewidth]{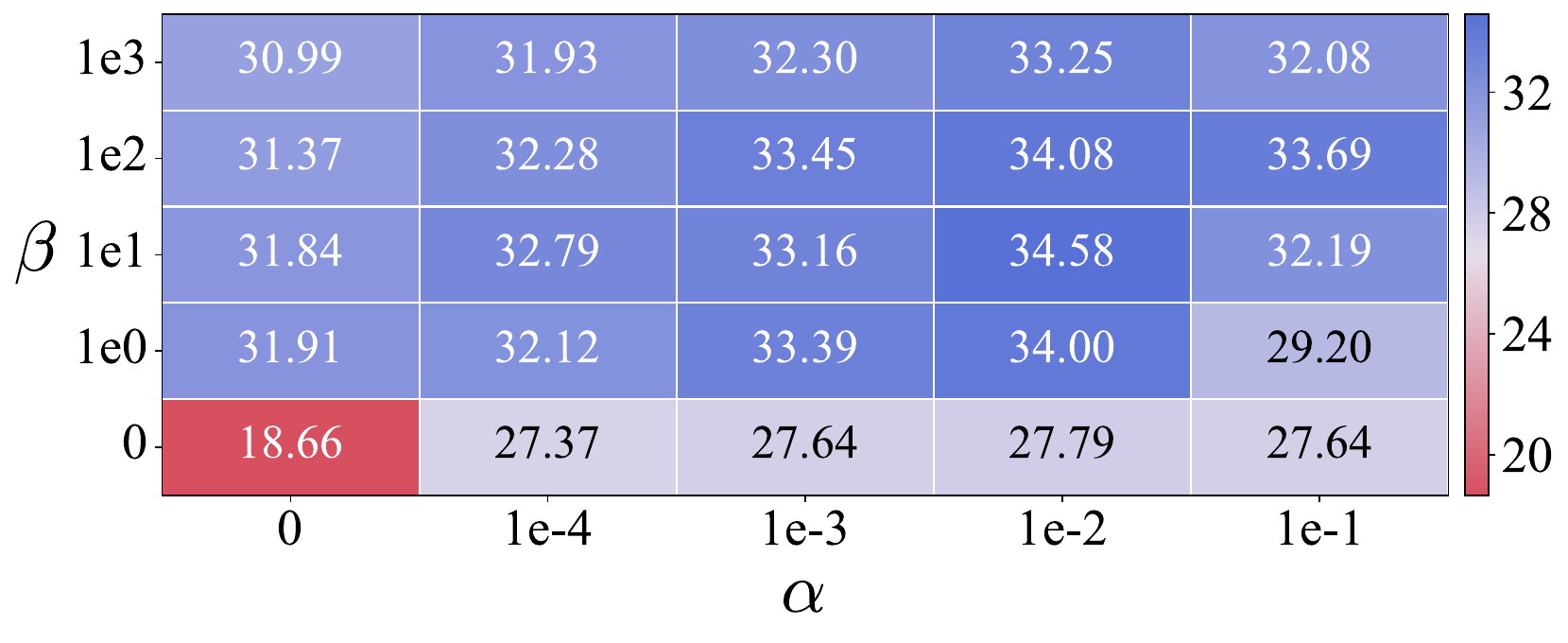}
	\captionof{figure}{
			Sensitivity to balancing hyperparameters $\alpha$ and $\beta$.
			See Section~\ref{subsec:q5} for details.
		}
	\label{fig:hyper}
\end{figure}
	%

\subsection{Runtime Analysis (Q4)}
\label{subsec:q4}
We conduct a runtime analysis to examine the computational overhead introduced by \method.
Figure~\ref{fig:runtime} illustrates the runtime ratio when \method ($N=50{,}000$, 30 iterations) is applied to each baseline for 4-bit quantization of the \clipbasesixteen model.
Additional runtime introduced by \method is minimal, accounting for only 1.71\% of the total runtime on average.
\method improves quantization performance with negligible runtime overhead.

\subsection{Ablation Study (Q5)}
\label{subsec:q5}
We analyze the contribution of \method components and investigate the sensitivity to the balancing hyperparameters.

\smallsection{Effect of proposed ideas}
Table~\ref{tab:ablation} evaluates the effect of each component, namely diversity-aware calibration (I1), vision-language alignment (I2), and representation distillation (I3).
4-bit quantized \clipbasesixteen by RepQ-ViT~\cite{RepQ-ViT} serves as the baseline, and \eurosat is the calibration data when I1 is not applied.
All components improve performance, while I3 plays the most important role.

\smallsection{Hyperparameter analysis}
Figure~\ref{fig:hyper} reports the 4-bit accuracy of \clipbasesixteen across different values of the balancing hyperparameters $\alpha$ and $\beta$.
We have two observations from the results.
First, the accuracy remains stable across a wide range of $\alpha$ and $\beta$ values.
This behavior suggests that \method performs reliably without careful tuning of $\alpha$ and $\beta$.
Second, the performance decreases substantially when $\beta$ is removed, which is consistent with Table~\ref{tab:ablation}.

\subsection{Application to Different Quantizers (Q6)}
\label{subsec:q6}
We further examine the adaptability of \method across diverse baseline quantizers.
Table~\ref{supp:tab:application} reports the multi-modal integration capability $\metricVLM{\cdot}$ of \llavaseven under W4A4 quantization, where only the visual encoder is quantized.
For each baseline, we compare the original quantizer with its counterpart enhanced by \method.
Across all five quantizers, applying \method improves performance on every task, yielding average gains ranging up to 1.86$\%p$.
These results demonstrate that \method is not only tied to a specific quantization scheme, but instead serves as a plug-and-play framework for improving various quantizers.

\begin{table}[t]
	\centering
	\caption{
		Task accuracy $\metricVLM{\cdot}$ [\%] of \llavaseven
		under W4A4 quantization, where only the visual encoder is quantized.
		\method consistently improves quantizers.
	}
	\setlength{\tabcolsep}{3pt}
	\renewcommand{\arraystretch}{0.9}
		\resizebox{\linewidth}{!}{
			\begin{tabular}{lccc>{\columncolor[rgb]{0.9, 0.9, 0.9}}cccc>{\columncolor[rgb]{0.9, 0.9, 0.9}}c}
				\hline
				\toprule
				\multirow{2}{*}{Method} & \multicolumn{4}{c}{Without \method} &
				\multicolumn{4}{c}{With \method} \\
				\cmidrule(lr){2-5} \cmidrule(lr){6-9}
				& \mmbenchShort$^*$ & \scienceqaShort$^*$ & \textvqaShort$^*$ & Avg.
				& \mmbenchShort$^*$ & \scienceqaShort$^*$ & \textvqaShort$^*$ & Avg. \\
				\midrule
				RTN~\cite{RTN} & 21.09 & 63.71 & 37.13 & 40.64 & 24.66 & 64.76 & 38.09 & 42.50 \\
				OPTQ~\cite{OPTQ} & 28.66 & 63.76 & 40.16 & 44.19 & 32.06 & 64.20 & 40.90 & 45.72 \\
				RepQ-ViT~\cite{RepQ-ViT} & 32.91 & 65.44 & 41.13 & 46.49 & 33.31 & 65.74 & 41.40 & 46.82 \\
				ERQ~\cite{ERQ} & 40.22 & 61.68 & 41.69 & 47.86 & 40.31 & 63.73 & 43.77 & 49.27 \\
				AdaLog~\cite{AdaLog} & 50.09 & 64.60 & 46.06 & 53.58 & 51.41 & 65.79 & 48.24 & 55.15 \\
				\bottomrule
				\hline
				\multicolumn{9}{l}{
					* \mmbenchShort: \mmbench,
					\scienceqaShort: \scienceqa,
					\textvqaShort: \textvqa.}
		\end{tabular}
		}
	\label{supp:tab:application}
\end{table}

\section{Conclusion}
\label{sec:conclusion}

We investigate the largely under-explored problem of quantizing reusable VLEs.
Our analysis shows that calibration data are critical to VLE quantization, whose construction should build upon ViT quantization while addressing additional challenges.
Based on these observations, we propose \method, a two-stage framework that first selects semantically diverse samples and then refines quantization parameters. 
\method consistently outperforms existing methods across diverse models, datasets, and quantization settings.
Future directions include dynamic calibration, automated hyperparameter search, and broader deployment in large-scale systems.

\section*{Acknowledgments}
This work was supported by Mobile eXperience (MX) Business, Samsung Electronics Co., Ltd.
U Kang is the corresponding author.

\bibliographystyle{ACM-Reference-Format}
\bibliography{main}

@String(CVPR  = {IEEE Conf. Comput. Vis. Pattern Recog.})

@String(ICCV  = {Int. Conf. Comput. Vis.})

@String(ECCV  = {Eur. Conf. Comput. Vis.})

@String(NeurIPS = {Adv. Neural Inform. Process. Syst.})

@String(ICML  = {Int. Conf. Mach. Learn.})

@String(ICLR  = {Int. Conf. Learn. Represent.})

@String(CVPRW = {IEEE Conf. Comput. Vis. Pattern Recog. Worksh.})

@String(AAAI  = {AAAI})

@String(IJCAI = {IJCAI})

@String(TMM   = {IEEE Trans. Multimedia})

@String(ACMMM = {ACM Int. Conf. Multimedia})

@String(CVPR  = {CVPR})

@String(ICCV  = {ICCV})

@String(ICCVW  = {ICCV Workshops})

@String(ECCV  = {ECCV})

@String(NeurIPS = {NeurIPS})

@String(ICML  = {ICML})

@String(ICLR  = {ICLR})

@String(CVPRW = {CVPRW})

@String(TMM   = {IEEE TMM})

@String(ACMMM = {ACM MM})

@String(ACL = {ACL})

@String(EMNLPF = {EMNLP Findings})

@String(EACLF = {EACL Findings})

@inproceedings{ImageNet,
        title = {ImageNet: A Large-Scale Hierarchical Image Database},
        author = {Deng, J. and Dong, W. and Socher, R. and Li, L.-J. and Li, K. and Fei-Fei, L.},
        booktitle = {CVPR},
        year = {2009}
}

@inproceedings{RepQ-ViT,
        title={Repq-vit: Scale reparameterization for post-training quantization of vision transformers},
        author={Li, Zhikai and Xiao, Junrui and Yang, Lianwei and Gu, Qingyi},
        booktitle={ICCV},
        year={2023}
}

@inproceedings{QuaRot,
        title={Quarot: Outlier-free 4-bit inference in rotated llms},
        author={Ashkboos, Saleh and Mohtashami, Amirkeivan and Croci, Maximilian L and Li, Bo and Cameron, Pashmina and Jaggi, Martin and Alistarh, Dan and Hoefler, Torsten and Hensman, James},
        booktitle={NeurIPS},
        year={2024}
}

@inproceedings{OPTQ,
        author={Frantar, Elias and Ashkboos, Saleh and Hoefler, Torsten and Alistarh, Dan},
        title={{OPTQ:} Accurate Quantization for Generative Pre-trained Transformers},
        booktitle={ICLR},
        year={2023},
}

@inproceedings{AdaLog,
        title={AdaLog: Post-Training Quantization for Vision Transformers with Adaptive Logarithm Quantizer},
        author={Wu, Zhuguanyu and Chen, Jiaxin and Zhong, Hanwen and Huang, Di and Wang, Yunhong},
        booktitle=ECCV,
        year={2024}
}

@inproceedings{SynQ,
        title={SynQ: Accurate Zero-shot Quantization by Synthesis-aware Fine-tuning},
        author={Kim, Minjun and Kim, Jongjin and Kang, U},
        booktitle=ICLR,
        year={2025}
}

@inproceedings{SPRINT,
        title={Accurate Sublayer Pruning for Large Language Models
        by Exploiting Latency and Tunability Information},
        author={Park, Seungchul and Lee, Sojin and Kim, Jongjin and Lee, Jinsik and Jo, Hyunsik and Kang, U},
        booktitle=IJCAI,
        year={2025}
}

@inproceedings{KPrune,
        title={Accurate Retraining-free Pruning for Pretrained Encoder-based Language Models},
        author={Park, Seungcheol and Choi, Hojun and Kang, U},
        booktitle=ICLR,
        year={2024}
}

@article{DMLabSurvey,
	title={A comprehensive survey of compression algorithms for language models},
	author={Park, Seungcheol and Choi, Jaehyeon and Lee, Sojin and Kang, U},
	journal={ACM Computing Surveys},
	volume={58},
	number={14},
	pages={1--35},
	year={2026},
}

@incollection{GholamiSurvey,
        title={A survey of quantization methods for efficient neural network inference},
        author={Gholami, Amir and Kim, Sehoon and Dong, Zhen and Yao, Zhewei and Mahoney, Michael W and Keutzer, Kurt},
        booktitle={Low-Power Computer Vision},
        pages={291-326},
        year={2022},
        publisher={Chapman and Hall/CRC}
}

@inproceedings{ZSQSurvey,
        title={Zero-shot Quantization: A Comprehensive Survey},
        author={Kim, Minjun and Choi, Jaehyeon and Lee, Jongkeun and Cho, Wonjin and Kang, U},
        booktitle=IJCAI,
        year={2025}
}

@inproceedings{LampQ,
        title={LampQ: Towards Accurate Layer-wise Mixed Precision Quantization for Vision Transformers},
        author={Kim, Minjun and Lee, Jaeri and Kim, Jongjin and Yun, Jeongin and Kwon, Yongmo and Kang, U},
        booktitle=AAAI,
        year={2026}
}

@inproceedings{RTN,
        title={Deep learning with limited numerical precision},
        author={Gupta, Suyog and Agrawal, Ankur and Gopalakrishnan, Kailash and Narayanan, Pritish},
        booktitle=ICML,
        year={2015},
}

@inproceedings{PQQP,
        title={Prune-then-Quantize or Quantize-then-Prune? Understanding the Impact of Compression Order in Joint Model Compression},
        author={Kim, Minjun and Choi, Jaehyeon and Yang, Hyunwoo and Kim, Jongjin and Song, Jinho and Kang, U},
        booktitle=ICLR,
        year={2026}
}

@inproceedings{PRACTISE,
        title={Practical network acceleration with tiny sets},
        author={Wang, G. and Wu, Jianxin},
        booktitle=CVPR,
        year={2023}
}

@inproceedings{SVFT,
        title={Svft: Parameter-efficient fine-tuning with singular vectors},
        author={Lingam, Vijay Chandra and Neerkaje, Atula and Vavre, Aditya and Shetty, Aneesh and Gudur, Gautham Krishna and Ghosh, Joydeep and Choi, Eunsol and Dimakis, Alex and Bojchevski, Aleksandar and Sanghavi, Sujay},
        booktitle=NeurIPS,
        year={2024}
}

@inproceedings{DoRA,
        title={Dora: Weight-decomposed low-rank adaptation},
        author={Liu, Shih-Yang and Wang, Chien-Yi and Yin, Hongxu and Molchanov, Pavlo and Wang, Yu-Chiang Frank and Cheng, Kwang-Ting and Chen, Min-Hung},
        booktitle=ICML,
        year={2024}
}

@inproceedings{RPS,
        title={In defense of parameter sharing for model-compression},
        author={Aditya Desai and Anshumali Shrivastava},
        booktitle=ICLR,
        year={2024},
}

@inproceedings{BasisSharing,
        title={Basis Sharing: Cross-Layer Parameter Sharing for Large Language Model Compression},
        author={Jingcun Wang and Yu-Guang Chen and Ing-Chao Lin and Bing Li and Grace Li Zhang},
        booktitle=ICLR,
        year={2025},
}

@inproceedings{N2UQ,
        title={Nonuniform-to-uniform quantization: Towards accurate quantization via generalized straight-through estimation},
        author={Liu, Zechun and Cheng, Kwang-Ting and Huang, Dong and Xing, Eric P and Shen, Zhiqiang},
        booktitle=CVPR,
        year={2022}
}

@inproceedings{AdaRound,
        title={Up or down? adaptive rounding for post-training quantization},
        author={Nagel, Markus and Amjad, Rana Ali and Van Baalen, Mart and Louizos, Christos and Blankevoort, Tijmen},
        booktitle=ICML,
        year={2020},
}

@inproceedings{i-BERT,
        title={I-bert: Integer-only bert quantization},
        author={Kim, Sehoon and Gholami, Amir and Yao, Zhewei and Mahoney, Michael W and Keutzer, Kurt},
        booktitle=ICML,
        year={2021},
}

@inproceedings{BiBERT,
        title={Bi{BERT}: Accurate Fully Binarized {BERT}},
        author={Haotong Qin and Yifu Ding and Mingyuan Zhang and Qinghua YAN and Aishan Liu and Qingqing Dang and Ziwei Liu and Xianglong Liu},
        booktitle=ICLR,
        year={2022},
}

@inproceedings{SigLIP,
        title={Sigmoid loss for language image pre-training},
        author={Zhai, Xiaohua and Mustafa, Basil and Kolesnikov, Alexander and Beyer, Lucas},
        booktitle=ICCV,
        year={2023}
}

@inproceedings{DFN,
        title={Data Filtering Networks},
        author={Alex Fang and Albin Madappally Jose and Amit Jain and Ludwig Schmidt and Alexander T Toshev and Vaishaal Shankar},
        booktitle=ICLR,
        year={2024},
}

@inproceedings{ViT,
        author={Alexey Dosovitskiy and  Lucas Beyer and Alexander Kolesnikov and Dirk Weissenborn and Xiaohua Zhai and Thomas Unterthiner and Mostafa Dehghani and Matthias Minderer and Georg Heigold and Sylvain Gelly and Jakob Uszkoreit and Neil Houlsby},
        title={An Image is Worth 16x16 Words: Transformers for Image Recognition at Scale},
        booktitle= ICLR,
        year={2021},
}

@inproceedings{CLIP,
        title={Learning transferable visual models from natural language supervision},
        author={Radford, Alec and Kim, Jong Wook and Hallacy, Chris and Ramesh, Aditya and Goh, Gabriel and Agarwal, Sandhini and Sastry, Girish and Askell, Amanda and Mishkin, Pamela and Clark, Jack and others},
        booktitle=ICML,
        year={2021},
}

@inproceedings{Q-VLM,
        title={Q-vlm: Post-training quantization for large vision-language models},
        author={Wang, Changyuan and Wang, Ziwei and Xu, Xiuwei and Tang, Yansong and Zhou, Jie and Lu, Jiwen},
        booktitle=NeurIPS,
        year={2024}
}

@inproceedings{QSLAW,
        title={Advancing multimodal large language models with quantization-aware scale learning for efficient adaptation},
        author={Xie, Jingjing and Zhang, Yuxin and Lin, Mingbao and Cao, Liujuan and Ji, Rongrong},
        booktitle=ACMMM,
        year={2024}
}

@inproceedings{MobileViCLIP,
        title={Mobileviclip: An efficient video-text model for mobile devices},
        author={Yang, Min and Jia, Zihan and Dai, Zhilin and Guo, Sheng and Wang, Limin},
        booktitle=ICCV,
        year={2025}
}

@inproceedings{MobileCLIP,
        title={Mobileclip: Fast image-text models through multi-modal reinforced training},
        author={Vasu, Pavan Kumar Anasosalu and Pouransari, Hadi and Faghri, Fartash and others},
        booktitle=CVPR,
        year={2024}
}

@inproceedings{LLaVA-MoD,
        title={{LL}a{VA}-MoD: Making {LL}a{VA} Tiny via MoE-Knowledge Distillation},
        author={Fangxun Shu and Yue Liao and Lei Zhang and Le Zhuo and Chenning Xu and Guanghao Zhang and Haonan Shi and Long Chan and TaoZhong and Zhelun Yu and Wanggui He and Siming Fu and Haoyuan Li and Si Liu and Hongsheng Li and Hao Jiang},
        booktitle=ICLR,
        year={2025},
}

@article{Imp,
        title={Imp: Highly capable large multimodal models for mobile devices},
        author={Shao, Zhenwei and Yu, Zhou and Yu, Jun and Ouyang, Xuecheng and Zheng, Lihao and Gai, Zhenbiao and Wang, Mingyang and Kuang, Zhenzhong and Ding, Jiajun},
        journal=TMM,
        year={2025},
        publisher={IEEE}
}

@inproceedings{Caltech101,
        title={Learning generative visual models from few training examples: An incremental bayesian approach tested on 101 object categories},
        author={Fei-Fei, Li and Fergus, Rob and Perona, Pietro},
        booktitle=CVPRW,
        year={2004},
}

@inproceedings{OxfordPets,
        title={Cats and dogs},
        author={Parkhi, O. M. and Vedaldi, Andrea and Zisserman, Andrew and Jawahar, C. V.},
        booktitle=CVPR,
        year={2012},
}

@inproceedings{StanfordCars,
        title={3d object representations for fine-grained categorization},
        author={Krause, Jonathan and Stark, Michael and Deng, Jia and Fei-Fei, Li},
        booktitle=ICCVW,
        year={2013}
}

@inproceedings{Flowers102,
        title={Automated flower classification over a large number of classes},
        author={Nilsback, Maria-Elena and Zisserman, Andrew},
        booktitle={ICVGIP},
        year={2008},
}

@inproceedings{Food101,
        title = {Food-101 -- Mining Discriminative Components with Random Forests},
        author = {Bossard, Lukas and Guillaumin, Matthieu and Van Gool, Luc},
        booktitle = ECCV,
        year = {2014}
}

@article{FGVCAircraft,
        title={Fine-grained visual classification of aircraft},
        author={Maji, Subhransu and Rahtu, Esa and Kannala, Juho and Blaschko, Matthew and Vedaldi, Andrea},
        journal={arXiv preprint arXiv:1306.5151},
        year={2013}
}

@InProceedings{DTD,
        Author    = {M. Cimpoi and S. Maji and I. Kokkinos and S. Mohamed and and A. Vedaldi},
        Title     = {Describing Textures in the Wild},
        Booktitle = CVPR,
        Year      = {2014}
}

@inproceedings{EuroSAT,
                title={Introducing EuroSAT: A Novel Dataset and Deep Learning Benchmark for Land Use and Land Cover Classification},
                author={Helber, Patrick and Bischke, Benjamin and Dengel, Andreas and Borth, Damian},
                booktitle={IGARSS},
                year={2018},
}

@article{UCF101,
        title={Ucf101: A dataset of 101 human actions classes from videos in the wild},
        author={Soomro, Khurram and Zamir, Amir Roshan and Shah, Mubarak},
        journal={arXiv preprint arXiv:1212.0402},
        year={2012}
}

@inproceedings{DeiT,
        title={Training data-efficient image transformers \& distillation through attention},
        author={Touvron, Hugo and Cord, Matthieu and Douze, Matthijs and others},
        booktitle=ICML,
        year={2021},
}

@inproceedings{Swin,
        title={Swin transformer: Hierarchical vision transformer using shifted windows},
        author={Liu, Ze and Lin, Yutong and Cao, Yue and Hu, Han and others},
        booktitle=ICCV,
        year={2021}
}

@inproceedings{DuQuant,
        title={Duquant: Distributing outliers via dual transformation makes stronger quantized llms},
        author={Lin, Haokun and Xu, Haobo and Wu, Yichen and Cui, Jingzhi and Zhang, Yingtao and Mou, Linzhan and Song, Linqi and Sun, Zhenan and Wei, Ying},
        booktitle={NeurIPS},
        year={2024}
}

@inproceedings{PTQ4ViT,
        title={Ptq4vit: Post-training quantization for vision transformers with twin uniform quantization},
        author={Yuan, Zhihang and Xue, Chenhao and Chen, Yiqi and Wu, Qiang and Sun, Guangyu},
        booktitle=ECCV,
        year={2022},
}

@inproceedings{VT-PTQ,
        title={Post-training quantization for vision transformer},
        author={Liu, Zhenhua and Wang, Yunhe and Han, Kai and Zhang, Wei and Ma, Siwei and Gao, Wen},
        booktitle=NeurIPS,
        volume={34},
        year={2021}
}

@inproceedings{ERQ,
        author={Yunshan Zhong and Jiawei Hu and You Huang and Yuxin Zhang and Rongrong Ji},
        title={ERQ: Error Reduction for Post-Training Quantization of Vision Transformers},
        booktitle=ICML,
        year={2024},
}

@inproceedings{LLaVA,
        title={Visual instruction tuning},
        author={Liu, Haotian and Li, Chunyuan and Wu, Qingyang and Lee, Yong Jae},
        booktitle=NeurIPS,
        year={2024}
}

@article{DPP,
        title={Determinantal point processes for machine learning},
        author={Kulesza, Alex and Taskar, Ben},
        journal={Foundations and Trends{\textregistered} in Machine Learning},
        volume={5},
        number={2-3},
        pages={123--286},
        year={2012},
        publisher={Emerald Publishing Limited}
}

@inproceedings{FQ-ViT,
        author={Yang Lin and
        Tianyu Zhang and
        Peiqin Sun and
        Zheng Li and
        Shuchang Zhou},
        title={FQ-ViT: Post-Training Quantization for Fully Quantized Vision Transformer},
        booktitle=IJCAI,
        year={2022},
}

@inproceedings{APQ-ViT,
        title={Towards accurate post-training quantization for vision transformer},
        author={Ding, Yifu and Qin, Haotong and Yan, Qinghua and Chai, Zhenhua and Liu, Junjie and Wei, Xiaolin and Liu, Xianglong},
        booktitle=ACMMM,
        year={2022}
}

@inproceedings{AIQViT,
        title={Aiqvit: Architecture-informed post-training quantization for vision transformers},
        author={Jiang, Runqing and Zhang, Ye and Wang, Longguang and Yu, Pengpeng and Guo, Yulan},
        booktitle=AAAI,
        year={2025}
}

@inproceedings{Platonic,
        title={The Platonic Representation Hypothesis},
        author={Huh, Minyoung and Cheung, Brian and Wang, Tongzhou and Isola, Phillip},
        booktitle=ICML,
        year={2024}
}

@inproceedings{RankCLIP,
        title={Rankclip: Ranking-consistent language-image pretraining},
        author={Zhang, Yiming and Zhao, Zhuokai and Chen, Zhaorun and Feng, Zhili and Ding, Zenghui and Sun, Yining},
        booktitle=ICCV,
        year={2025}
}

@inproceedings{EfficientQAT,
        title={Efficientqat: Efficient quantization-aware training for large language models},
        author={Chen, Mengzhao and Shao, Wenqi and Xu, Peng and Wang, Jiahao and Gao, Peng and Zhang, Kaipeng and Luo, Ping},
        booktitle=ACL,
        year={2025}
}

@inproceedings{OpenCLIP,
        title={Reproducible scaling laws for contrastive language-image learning},
        author={Cherti, Mehdi and Beaumont, Romain and Wightman, Ross and Wortsman, Mitchell and Ilharco, Gabriel and Gordon, Cade and Schuhmann, Christoph and Schmidt, Ludwig and Jitsev, Jenia},
        booktitle=CVPR,
        year={2023}
}

@inproceedings{APHQ-ViT,
        title={Aphq-vit: Post-training quantization with average perturbation hessian based reconstruction for vision transformers},
        author={Wu, Zhuguanyu and Zhang, Jiayi and Chen, Jiaxin and Guo, Jinyang and Huang, Di and Wang, Yunhong},
        booktitle=CVPR,
        year={2025}
}

@inproceedings{LLaVAoneFive,
        title={Improved baselines with visual instruction tuning},
        author={Liu, Haotian and Li, Chunyuan and Li, Yuheng and Lee, Yong Jae},
        booktitle=CVPR,
        year={2024}
}

@inproceedings{ScienceQA,
        title={Learn to Explain: Multimodal Reasoning via Thought Chains for Science Question Answering},
        author={Lu, Pan and Mishra, Swaroop and Xia, Tony and Qiu, Liang and Chang, Kai-Wei and Zhu, Song-Chun and Tafjord, Oyvind and Clark, Peter and Ashwin Kalyan},
        booktitle=NeurIPS,
        year={2022}
}

@inproceedings{MMBench,
        title={Mmbench: Is your multi-modal model an all-around player?},
        author={Liu, Yuan and Duan, Haodong and Zhang, Yuanhan and Li, Bo and Zhang, Songyang and Zhao, Wangbo and Yuan, Yike and Wang, Jiaqi and He, Conghui and Liu, Ziwei and others},
        booktitle=ECCV,
        year={2024},
}

@inproceedings{TextVQA,
        title={Towards vqa models that can read},
        author={Singh, Amanpreet and Natarajan, Vivek and Shah, Meet and Jiang, Yu and Chen, Xinlei and Batra, Dhruv and Parikh, Devi and Rohrbach, Marcus},
        booktitle=CVPR,
        year={2019}
}

@inproceedings{Adam,
        author={Diederik P. Kingma and Jimmy Ba},
        title={Adam: {A} Method for Stochastic Optimization},
        booktitle=ICLR,
        year={2015},
}

@inproceedings{DPP-MAP,
        title={Fast greedy map inference for determinantal point process to improve recommendation diversity},
        author={Chen, Laming and Zhang, Guoxin and Zhou, Eric},
        booktitle=NeurIPS,
        year={2018}
}

@article{Qwen25VL,
	title={Qwen2.5-VL Technical Report}, 
	author={Shuai Bai and Keqin Chen and Xuejing Liu and Jialin Wang and Wenbin Ge and Sibo Song and others},
	journal={arXiv preprint arXiv:2502.13923},
	year={2025},
}

@inproceedings{SharVeT,
	title={SharVeT: Similarity-aware Parameter Sharing with Vector-based Tuning for Efficient LLM Compression},
	author={Yun, Jeongin and Lee, Jaeri and Kim, Jongjin and Kim, Minjun and Song, Jinho and Kang, U},
	booktitle=ACL,
	year={2026}
}

@inproceedings{ResCode,
	title={{ResCode}: Accurate Expert Compression of Sparse MoE Models via Residual-code Restoration},
	author={Yang, Hyunwoo and Kim, Minjun and Kang, U},
	booktitle={The 2026 Conference on Empirical Methods in Natural Language Processing},
	year={2026}
}

@inproceedings{ACED,
	title={{ACED}: Accurate and Cost-efficient Multi-basis Expert Decomposition for MoE-based LLM Compression},
	author={Kwon, Yongmo and Kim, Minjun and Yang, Hyunwoo and Kang, U},
	booktitle=EACLF,
	year={2027}
}

@inproceedings{UniQuanF,
	title={Unifying Uniform and Binary-coding Quantization for Accurate Compression of Large Language Models},
	author={Park, Seungcheol and Bae, Jeongin and Kwon, Beomseok and Kim, Minjun and Kim, Byeongwook and Kwon, Se Jung and Kang, U and Lee, Dongsoo},
	booktitle=ACL,
	year={2025},
}

@article{SensiMix,
	author = {Piao, Tairen AND Cho, Ikhyun AND Kang, U.},
	journal = {PLOS ONE},
	publisher = {Public Library of Science},
	title = {SensiMix: Sensitivity-Aware 8-bit index \& 1-bit value mixed precision quantization for BERT compression},
	year = {2022},
	month = {04},
	volume = {17},
	pages = {1-22},
	number = {4},
}

@article{Falcon,
	author = {Jun{-}Gi Jang and
	Chun Quan and
	Hyun Dong Lee and
	U Kang},
	title = {Falcon: lightweight and accurate convolution based on depthwise separable
	convolution},
	journal = {Knowl. Inf. Syst.},
	volume = {65},
	number = {5},
	pages = {2225--2249},
	year = {2023},
}

@article{Pea-KD,
	author = {Cho, Ikhyun AND Kang, U},
	journal = {PLOS ONE},
	publisher = {Public Library of Science},
	title = {Pea-KD: Parameter-efficient and accurate Knowledge Distillation on BERT},
	year = {2022},
	month = {02},
	volume = {17},
	pages = {1-12},
	number = {2},
}

@inproceedings{LS-ViT,
	title={LS-ViT: Least-Squares Hessian Based Block Reconstruction for Low-Bit Post-Training Quantization of Vision Transformers},
	author={Hwang, Hyunha and Nguyen, Xuan Truong and Lee, Hyuk-Jae},
	booktitle=CVPR,
	year={2026}
}

@inproceedings{Flickr30k,
	title={Flickr30k entities: Collecting region-to-phrase correspondences for richer image-to-sentence models},
	author={Plummer, Bryan A and Wang, Liwei and Cervantes, Chris M and Caicedo, Juan C and Hockenmaier, Julia and Lazebnik, Svetlana},
	booktitle=ICCV,
	year={2015}
}

@inproceedings{KegNet,
	title = {Knowledge Extraction with No Observable Data},
	author = {Yoo, Jaemin and Cho, Minyong and Kim, Taebum and Kang, U},
	booktitle = NeurIPS,
	year = {2019},
}

@article{PET,
	author = {Jeon, Hyojin AND Park, Seungcheol AND Kim, Jin-Gee AND Kang, U.},
	journal = {PLOS ONE},
	title = {PET: Parameter-efficient Knowledge Distillation on Transformer},
	year = {2023},
	month = {07},
	volume = {18},
	pages = {1-21},
	number = {7},
}

@inproceedings{ZEST,
	title={Accurate Zero-shot Quantization via Hierarchical Teacher-Assistant Distillation},
	author={Cho, Wonjin and Yun, Jeongin and Kang, U},
	booktitle=ECCV,
	year={2026}
}

@article{Paint,
	author = {Choi, Jaehyeon AND Kim, Minjun AND Kang, U},
	journal = {PLOS ONE},
	publisher = {Public Library of Science},
	title = {Paint: Accurate, efficient, and sparse Model Inversion via peripheral sparsification and anchor alignment},
	year = {2026},
	month = {11},
	volume = {21},
	pages = {1-19},
}

@inproceedings{Dive,
	title = {Dive: Accurate and Efficient Video Large Language Models for Lifespan Question via Head-wise Visual {KV} Cache Compression},
	author = {Hong, Sanghwa and
	Kim, Jongjin and
	Kang, U},
	booktitle = EMNLPF,
	year = {2026},
}

\appendix


\section{Algorithm}
\label{supp:sec:algorithm}

Algorithm~\ref{alg:calib_method} outlines the diversity-aware selection process of \method.
\method solves a DPP-MAP problem on a regularized kernel constructed from the cosine similarities to obtain a calibration subset with high embedding diversity.
At each step, we select the sample with the largest log-determinant gain and update the corresponding residual gains for the remaining candidates incrementally.
These updates rely on a Cholesky-based factorization that evaluates the gains efficiently without recomputing determinants from scratch, following the fast DPP-MAP inference~\cite{DPP-MAP}.
Algorithm~\ref{alg:method} outlines \method, an accurate VLE quantization method.
Note that any quantization method applicable to VLEs may serve as quantizer $\quant{\cdot}$ for \method.
We adopt AdaLog~\cite{AdaLog} as $\quant{\cdot}$ in the main experiments because it generally performs better.

\setlength{\textfloatsep}{16pt}
\begin{algorithm}[t]
	\caption{Diversity-aware Calibration of \method}
	\label{alg:calib_method}
	\begin{algorithmic}[1]
		\Statex \hspace*{-\algorithmicindent}
		\textbf{Input:} A pre-trained VLE $\model$, candidate pool $\candidateSet=\{(\textbf{x}_i, y_i)\}_{i=1}^{N}$, and set size $S$.
		\Statex \hspace*{-\algorithmicindent}
		\textbf{Output:} Diverse calibration subset $\calibDataset$ of size $S$.
		
		\State Extract visual embeddings $\{\vleEmb_i\}_{i=1}^{N}$ for all candidate samples with VLE $\model$
		\State Normalize embeddings $\{\vleEmb_i\}_{i=1}^{N}$ to unit length as $\{\unitEmb_i\}_{i=1}^{N}$
		\State Construct the cosine-similarity matrix $\mathbf{K}$ where $\mathbf{K}_{ij}=\unitEmb_i^\top \unitEmb_j$
		\State Construct the regularized DPP kernel
		$\bar{\mathbf{K}}=\mathbf{I}+\lambda\mathbf{K}$
		\State Initialize calibration index set $\selectedIndex \leftarrow \emptyset$
		
		\For {$t\gets 1$ to $S$} 		\Comment {Diversity maximization (DPP-MAP)}
		\State Update the determinant gains $\det(\bar{\mathbf{K}}_{\selectedIndex \cup \{i\}})$ for remaining candidates $i \notin \selectedIndex$
		\State Select the candidate $i^\star = \arg\max_{i \notin \selectedIndex}
		\det(\bar{\mathbf{K}}_{\selectedIndex \cup \{i\}})$ that yields the largest determinant gain
		\State Add the selected index $i^\star$ to subset $\selectedIndex \leftarrow \selectedIndex \cup \{i^\star\}$
		\EndFor
		
		\State Construct calibration set $\mathcal{D}_{cal} \leftarrow \{(\textbf{x}_i,y_i)\mid i\in \selectedIndex\}$
		\State \Return $\mathcal{D}_{cal}$
	\end{algorithmic}
\end{algorithm}

\setlength{\textfloatsep}{16pt}
\begin{algorithm}[t]
	\caption{Quantization Procedure of \method}
	\label{alg:method}
	\begin{algorithmic}[1]
		\Statex \hspace*{-\algorithmicindent}
		\textbf{Input:} A pre-trained VLE $\model$, paired text encoder $\textModel$, candidate pool $\mathcal{C}$, calibration budget $S$, target bit-width $B$, base quantizer $\quant{\cdot}$, balancing hyperparameters $\alpha,\beta$, and number of $epochs$.
		
		\Statex \hspace*{-\algorithmicindent} \textbf{Output: } Quantized VLE $\quantModel$ within the $B$-bit limit
		
		\State Select calibration dataset $\calibDataset \leftarrow Algorithm~\ref{alg:calib_method}$
		\Comment{Idea 1}
		\State Initialize the quantized model $\quantModel \leftarrow \quant{\model}$
		\State Freeze the full-precision VLE $\model$ and its paired text encoder $\textModel$
		\State Make quantization parameters in $\quantModel$ learnable
		\State Extract full-precision image embeddings $\{\vleEmb_i\}_{i=1}^{S}$ from $\model$ for each image in $\calibDataset$
		\State Extract text embeddings $\{\textEmb_i\}_{i=1}^{S}$ from $\textModel$ for each text in $\calibDataset$
		%
		\For {$t\gets 1$ to $epochs$}
		\For {each mini-batch $\mathcal{B}\subset\calibDataset$}
		\State Extract quantized image embeddings $\{\vleQuantEmb_i\}_{i\in\mathcal{B}}$ with $\quantModel$
		\State Compute the alignment loss $\lossAlign$
		\Comment{Idea 2}
		\State Compute the representation loss $\lossRepr$
		\Comment{Idea 3}
		\State Form total objective $\lossMethod \leftarrow \alpha\lossAlign + \beta\lossRepr$
		\State Minimize $\lossMethod$ by updating $\quantModel$
		\EndFor
		\EndFor
		
		\State \Return $\quantModel$
	\end{algorithmic}
\end{algorithm}



\section{Further Discussion and Experiments}
\label{supp:sec:discussion}
We provide the proof of Theorem~\ref{thm:thm1} and present additional results.

\subsection{Proof of Theorem~\ref{thm:thm1}}
\label{supp:subsec:proof}
%
\begin{proof}
	We analyze the additional time complexity of \method in two steps:
	diversity-aware calibration and quantization-parameter refinement.
	We exclude the cost of the chosen base quantizer $\quant{\cdot}$.
	
	Diversity-aware calibration first requires extracting visual embeddings for all samples in the candidate pool $\mathcal{C}$.
	For each candidate sample, \method performs one forward pass through the full-precision VLE $\model$, which requires $O(NT_{\model})$.
	Then, \method constructs the cosine-similarity kernel over the candidate embeddings.
	Let $\mathbf{u}_i$ denote the embedding of the $i$-th candidate sample.
	The kernel entry is computed as $K_{ij} = \mathbf{u}_i^\top \mathbf{u}_j $, which requires $O(N^2 d)$ to compute all pairwise similarities for $N$ candidates.
	As the embedding dimension $d$ is fixed for a given VLE architecture, this term becomes $O(N^2)$.
	After constructing the kernel, \method selects $S$ calibration samples by greedy DPP-MAP inference~\cite{DPP-MAP}.
	The subset-selection cost is $O(NS^2)$, where $N >> S$.
	Therefore, the dominant cost of the calibration-selection stage is
	\[
	O(NT_{\model} + N^2 + NS^2) = O(NT_{\model} + N^2).
	\]
	
	For quantization-parameter refinement, the model-update cost is
	$O(E S T_{\model^Q})$,
	where $E$ is the number of calibration steps.
	As $T_{\model^Q}$ is of the same order as $T_{\model}$ up to a constant factor, the refinement cost is absorbed by $O(NT_{\model})$.
	
	Combining all steps, the full additional cost is $O(NT_{\model} + N^2)$.
\end{proof}

\begin{figure}[t]
	\centering
	\includegraphics[width=0.9\linewidth]{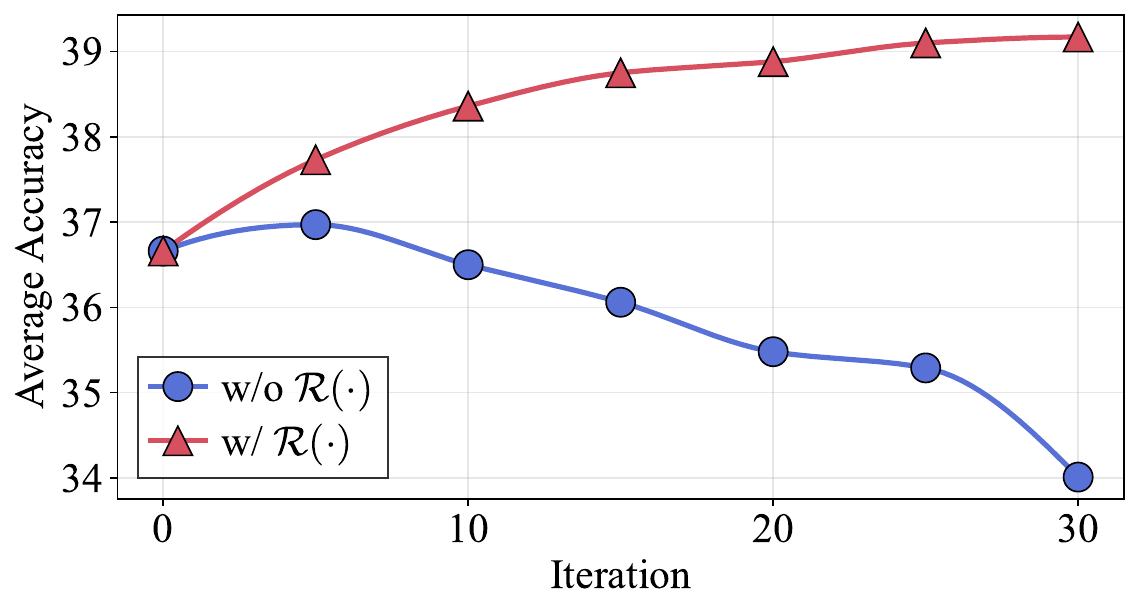}
	\caption{
		Effect of the weight regularizer $\mathcal{R}(\cdot)$ on W4A8 cross-domain accuracy of CLIP-B/16.
		The regularizer prevents late-stage performance degradation and yields stable improvement under the limited calibration budget.
	}
	\label{supp:fig:reg}
\end{figure}
%
%

\subsection{Effect of Regularization $\lossReg(\cdot)$}
\label{supp:subsec:reg}
We examine the effect of the weight regularization term $\lossReg(\cdot)$ described in the main paper.
The regularization term $\lossReg(\cdot)$ penalizes deviations between the quantized weights and the original pre-trained weights.
Specifically, we impose an $\ell_2$ penalty on the difference between the quantized and pre-trained weights:
\[\lossReg(\quantModel; \model)=\sum_{i=1}^{L}{\| \mathbf{W}_i^{\quantonly} - \mathbf{W}_i \|_2^2},\]
where $L$ is the number of weight tensors, and
$\mathbf{W}_i$ and $\mathbf{W}_i^{\quantonly}$ denote the $i$-th weight tensor of $\model$ and $\quantModel$, respectively.

To analyze the effect of the regularization loss, we measure the performance change before and after introducing the term.
Figure~\ref{supp:fig:reg} reports the average performance $\metricMulti{\cdot}$ of the \clipbasesixteen model with W4A8 quantization.
When only the two proposed losses are applied (blue), performance increases slightly at first but soon drops sharply as iterations proceed.
Such behavior likely reflects overfitting caused by optimization with only a limited number of calibration samples.
In contrast, applying $\lossReg(\cdot)$ (red) encourages the quantized weights to remain close to their originals, leading to stable convergence.
In summary, $\lossReg(\cdot)$ helps mitigate performance degradation when the calibration set is limited.

%
%
%
%

%
%

\subsection{Comparison with Recent Quantizers}
\label{supp:subsec:recent}
We compare \method with recent ViT quantizers (APHQ-ViT~\cite{APHQ-ViT} and LS-ViT~\cite{LS-ViT}) to examine whether its improvements remain consistent against stronger baselines.
Table~\ref{supp:tab:recent} reports the average cross-domain accuracy $\metricMulti{\cdot}$ of \clipbasesixteen across four quantization settings.
Applying \method improves both AdaLog and LS-ViT across all settings, with larger gains under aggressive W4A4 quantization.
\method combined with LS-ViT achieves the highest accuracy in every setting, while the maximum improvement reaches up to 7.84$\%$p.
These results demonstrate that \method complements recent quantizers.

\begin{table}[t]
	\centering
	\caption{
		Average cross-domain accuracy $\metricMulti{\cdot}$ [\%] of \clipbasesixteen across different bit-widths.
		See Appendix~\ref{supp:subsec:recent} for details.
	}
	\setlength{\tabcolsep}{4pt}
	\renewcommand{\arraystretch}{0.8}
	\resizebox{\linewidth}{!}{
		\begin{tabular}{lcccc}
			\hline
			\toprule
			Method & W8A8 & W4A8 & W6A6 & W4A4 \\
			\midrule
			AdaLog~\cite{AdaLog}
			& 64.18 & 50.90 & 61.23 & 26.74 \\
			APHQ-ViT~\cite{APHQ-ViT}
			& 64.13 & 58.42 & 61.19 & 27.15 \\
			LS-ViT~\cite{LS-ViT}
			& \underline{64.36} & \underline{62.25} & 61.86 & 29.83 \\
			\midrule
			\textbf{\method (+AdaLog)}
			& 64.20 & 52.53 & \underline{63.54} & \underline{34.58} \\
			\textbf{\method (+LS-ViT)}
			& \textbf{64.56} & \textbf{62.53} & \textbf{63.76} & \textbf{37.23} \\
			\bottomrule
			\hline
		\end{tabular}
	}
	\label{supp:tab:recent}
\end{table}

\subsection{Image-Text Retrieval}
\label{supp:subsec:retrieval}
We evaluate image-text retrieval to examine whether quantized VLEs preserve cross-modal representations beyond classification and VLM tasks.
Table~\ref{supp:tab:retrieval} reports image-to-text and text-to-image recall of \clipbasesixteen on Flickr30K~\cite{Flickr30k} under W4A4 quantization without task-specific tuning.
Note that the text encoder is kept in full precision.
Applying \method improves every retrieval metric for both AdaLog and LS-ViT, with gains of up to 11.2\%p.
These results indicate that \method effectively preserves the cross-modal structure required for image-text retrieval.

\begin{table}[t]
	\centering
	\caption{
		Image-text retrieval performance [\%] of
		\clipbasesixteen on Flickr30K under W4A4.
		See Appendix~\ref{supp:subsec:retrieval} for details.
	}
	\setlength{\tabcolsep}{5pt}
	\renewcommand{\arraystretch}{0.8}
	\resizebox{\linewidth}{!}{
		\begin{tabular}{lcccc}
			\hline
			\toprule
			\multirow{2}[3]{*}{Method}
			& \multicolumn{2}{c}{Image-to-Text}
			& \multicolumn{2}{c}{Text-to-Image} \\
			\cmidrule(lr){2-3}
			\cmidrule(lr){4-5}
			& R@1 & R@10 & R@1 & R@10 \\
			\midrule
			Full Precision
			& 81.5 & 98.8 & 61.1 & 91.5 \\
			\midrule
			AdaLog~\cite{AdaLog}
			& 28.8 & 64.7 & 25.4 & 61.2 \\
			APHQ-ViT~\cite{APHQ-ViT}
			& 43.2 & 77.4 & 33.3 & 73.1 \\
			LS-ViT~\cite{LS-ViT}
			& \underline{50.0} & \underline{84.2}
			& \underline{40.4} & \underline{77.7} \\
			\midrule
			\textbf{\method (+AdaLog)}
			& 39.5 & 74.5 & 31.6 & 72.4 \\
			\textbf{\method (+LS-ViT)}
			& \textbf{52.7} & \textbf{84.5}
			& \textbf{42.1} & \textbf{77.9} \\
			\bottomrule
			\hline
		\end{tabular}
	}
	\label{supp:tab:retrieval}
\end{table}

\subsection{Usage of AI Assistants}
We employ ChatGPT (GPT-5.4 and GPT-5.5 Pro) for language polishing purposes, specifically for improving grammar and clarity at the sentence level.
We do not use them for research-related tasks, including theoretical and empirical analyses. 
%

\end{document}